\documentclass[twocolumn]{main}
\paperstyle{fancy}
\papercolor{green}

\graphicspath{{figures/}{./}}

\definecolor{scoreaccent}{RGB}{232,241,250}
\newcommand{\bestmetric}[1]{\cellcolor{scoreaccent}\textbf{#1}}

\usepackage{float}

\usepackage{adjustbox}

\title{RIVEN: Reaction Intent Vector and Evidence Network for Egocentric Reaction Motion Generation}

\author[1,\ast]{\mbox{Wenshuo Chen}}
\author[1,\ast]{\mbox{Kan CHENG}}
\author[1]{\mbox{Zhenhao Wang}}
\author[1]{\mbox{Junze Zhu}}
\author[1]{\mbox{Shaofeng Liang}}
\author[1]{\mbox{Lianglong ZHAO}}
\author[2]{\mbox{Jianfei Song}}
\author[1]{\mbox{Songning Lai}}
\author[1]{\mbox{Yutao Yue}}
\affiliation[1]{DI$^2$ Lab, The Hong Kong University of Science and Technology (Guangzhou)}
\affiliation[2]{LimX Dynamics}
\contribution[\ast]{Equal contribution}

\abstract{
Egocentric reaction motion generation requires predicting how a camera wearer
may physically respond to an observed event, rather than recognizing the event
or synthesizing motion from an explicit action description. We study this task
with real first-person videos that end before the reaction begins. Given such a
clip and a fixed, sample-independent instruction, the goal is to generate a
plausible 3D whole-body reaction for the wearer. Existing datasets provide
incomplete supervision: egocentric benchmarks focus on action labels,
text-to-motion assumes the action is given, and reaction datasets are
third-person or synthetic. We introduce EgoReReal, 2{,}280 video--text--motion
triples from 754 source groups across five everyday scenarios. Each clip is
paired with a human-written reaction description and motion captured from a
performer reenacting the described response, represented in HumanML3D features.
We propose RIVEN, which extracts prompt-end hidden states from a
vision--language model (VLM) and converts them into two conditioning pathways:
a Reaction Intent Vector (RIV) used as a global prefix, and an Addressable
Evidence Memory (AEM) that each decoding layer can query. A residual VQ-VAE and
a masked--residual transformer generate motion under these conditions. On a
source-disjoint split, RIVEN achieves the lowest FID under our in-domain
evaluator and improves R@1/R@2/R@3 over HERO and adapted text-to-motion
baselines; gains over NOUS on retrieval are smaller. In a blind study, RIVEN outperforms HERO and NOUS on plausibility and realism. Ablations show that combining both pathways outperforms
either alone, and hidden-state conditioning outperforms generated text. Code and data
will be released.
}

\hypersetup{pdfauthor={Wenshuo Chen, Kan CHENG, Zhenhao Wang, Junze Zhu, Shaofeng Liang, Lianglong ZHAO, Jianfei Song, Songning Lai, Yutao Yue}}

\newcommand{\maketitlesupplementary}{%
  \clearpage
  \twocolumn[%
    \noindent{\Large\sffamily\bfseries\color{accentcolor}Appendix\par}%
    \vspace{0.25em}%
    {\color{rulecolor!70}\rule{\textwidth}{0.65pt}}\par%
    \vspace{0.6em}%
  ]%
  \addcontentsline{toc}{section}{Appendix}%
}
\begin{document}
\makeatletter
\hypersetup{pdftitle={\sa@title}}
\twocolumn[{\sa@maketitle\vskip 0.3cm
\begin{minipage}{\textwidth}

  \centering
  \includegraphics[width=0.85\textwidth]{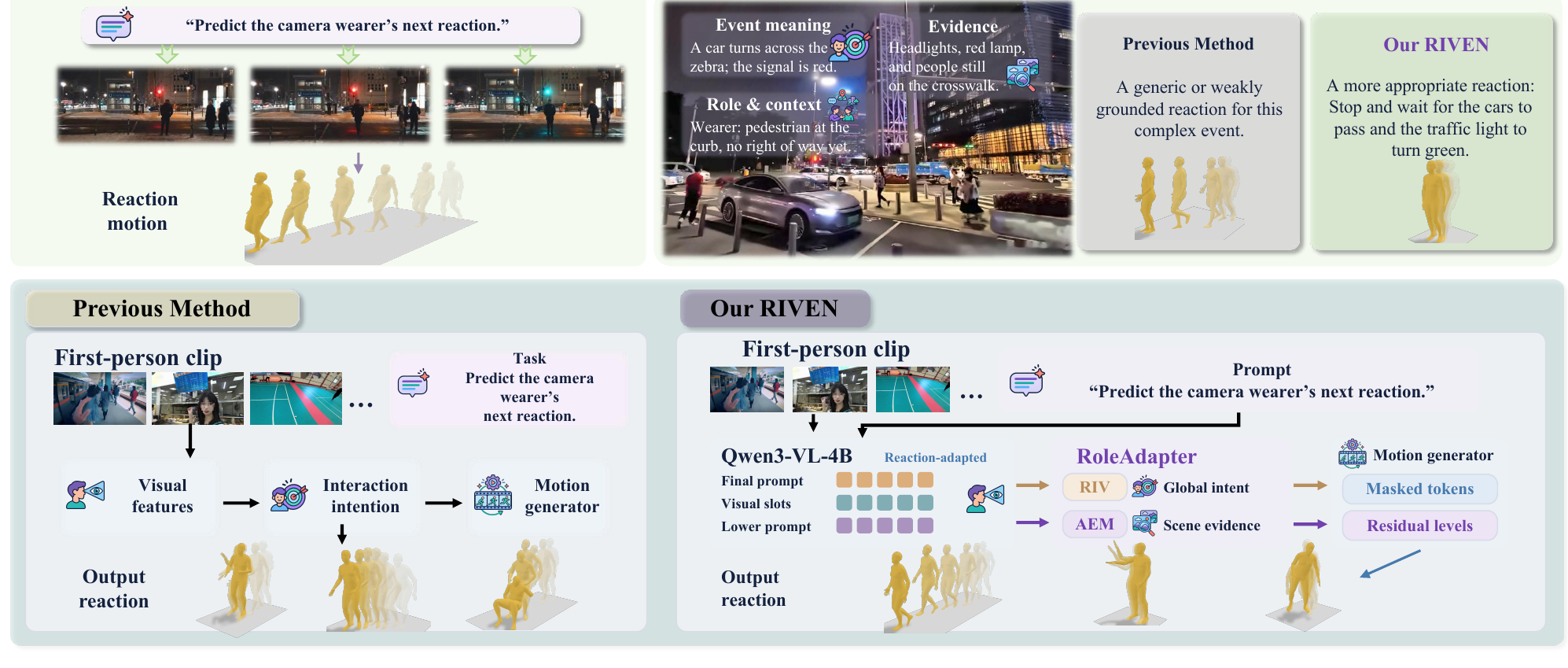}
  \captionsetup{hypcap=false}\captionof{figure}{\textbf{Task and method overview of RIVEN.} From a
  first-person clip that ends at reaction onset plus a fixed instruction, the
  model generates the wearer's next whole-body reaction (top left); in a
  nighttime street-crossing scenario, an appropriate reaction is to wait for a
  turning vehicle before entering the crosswalk (top right). Bottom: three test
  clips under a prior interaction-driven design and under \textbf{RIVEN}, which
  conditions the generator on a reaction intent vector (RIV) and an addressable
  evidence memory (AEM). Motion trails show the first of the $S=15$ generated
  samples, without sample-specific selection.}
  \label{fig:teaser}
\end{minipage}\vskip 0.15cm}]
\makeatother
\clearpage

\vspace*{-12pt}

\section{Introduction}
\label{sec:intro}

Embodied agents must respond to events in their surroundings, such as catching
a falling cup, stepping aside for a pedestrian, or returning a greeting.
Understanding the scene is only part of the problem; the agent must also
decide how to respond. First-person video captures the
visual context for this decision. Video understanding can describe what is
happening~\cite{Grauman_2022_CVPR,NEURIPS2023_90ce332a,Grauman_2024_CVPR,liang2025cognitive,chen2026aerialmind}, and text-to-motion
generation can synthesize a 3D body motion from a written
description~\cite{Guo_2022_CVPR,Guo_2024_CVPR}. However, the first focuses on recognition or anticipation, and the second
assumes the action is given. We therefore study how to infer an
appropriate reaction from a real first-person observation and synthesize it as a
3D whole-body motion.

We study \emph{egocentric reaction motion generation}. Given a first-person clip
ending before the reaction and a fixed instruction that contains no
sample-specific answer, a model generates the 3D whole-body motion the wearer
could perform next. We focus on a single immediate reaction. The protocol
supplies the reference duration to all methods, including baselines; models are
therefore evaluated on the generated motion, not on duration prediction.

Three lines of work approach this setting from different angles. Egocentric
action anticipation~\cite{Grauman_2022_CVPR,10.1007/978-3-030-01225-0_44} predicts a closed-set
label and specifies neither pose nor trajectory. Text-to-motion
takes the intent as given in text, so it does not infer what the wearer should
do. Third-person reaction synthesis~\cite{Xu_2024_CVPR_RegenNet,liang2024intergen,Xu_2024_CVPR} predicts
one person's response to another person's motion; in our setting, the reacting
person is the wearer and the target reaction is not visible in the input.

Existing resources provide incomplete supervision for this setting.
ViMo~\cite{Yu_2025_ICCV} pairs videos with reaction motions drawn from existing
motion resources or a generator, yielding 3,500 pairs but only 2,000 unique
motions and no reaction description authored for each clip. HRD~\cite{zhang2026egoreactegocentricvideodriven3d}
relies on a synthetic pipeline. The challenge is not simply to pair a video
with a motion, but to establish what constitutes an appropriate response to
the observed situation without exposing the target reaction in the input.

To this end, we introduce \textbf{EgoReReal}, a benchmark of 2{,}280
video--text--motion triples spanning five categories (\cref{fig:teaser}).
Unlike resources built from reused or synthetic motions, EgoReReal pairs real
first-person footage with human-authored reaction descriptions and motion
captured specifically for the described response by five performers. The
clips and descriptions are restricted to pre-reaction observations, and the
motion is represented in a body-centered frame at reaction onset, independent
of camera movement. Unlike text-conditioned motion generation, the description
provides training and retrieval supervision but is never a generation input.
Rather than treating the wearer's future motion as a unique target to
reconstruct, we regard the captured reaction as one plausible response.
EgoReReal thus requires models to infer \emph{what to do} from visual context
and synthesize \emph{how to do it} as whole-body motion.

Even with this dataset, generating an appropriate reaction requires more than
visual feature extraction. A motion can look plausible yet be inappropriate for
the situation---whether the person ahead is a colleague or a stranger, how
severe the risk is, which object is reachable. This knowledge is difficult to
learn from a few thousand clips, so we use a pretrained vision--language model
(VLM)~\cite{NEURIPS2022_960a172b,bai2025qwen3vltechnicalreport}. HERO shows that a video
backbone can supply interaction intent~\cite{Yu_2025_ICCV}, but its condition is
still mainly visual and learned from the same limited data. The remaining challenge is to turn VLM representations into effective
conditioning signals.

We propose RIVEN. It extracts hidden states from
Qwen3-VL-4B-Instruct~\cite{bai2025qwen3vltechnicalreport} after processing the clip and instruction,
before any answer token, and uses a RoleAdapter to construct two conditioning
representations: the Reaction Intent Vector (RIV), a global prefix, and the
Addressable Evidence Memory (AEM), key--value memory at every decoding layer.
The pathways are combined only inside the decoder: RIV represents the overall
intention, while AEM retains spatial cues such as position and orientation that
guide where the wearer should reach. A residual VQ-VAE~\cite{NIPS2017_7a98af17}
defines motion codes and a masked--residual transformer generates them. Inference
uses the hidden states directly, without generating text.

On the unseen-source test split, RIVEN achieves the lowest FID under our
in-domain evaluator and improves R@1/R@2/R@3 over HERO and adapted
text-to-motion baselines; retrieval gains over NOUS are smaller. In a blind
human study, it receives higher plausibility and motion-realism ratings than
HERO and NOUS, although below the captured reference motions. We make three
contributions:
\begin{itemize}[leftmargin=*,noitemsep,topsep=0pt]
\item We introduce EgoReReal, 2{,}280 real first-person video--text--motion
triples with human-authored reaction descriptions and captured reaction motion.
\item We propose RIVEN, which converts one VLM forward pass across layers into
two independently ablatable conditioning pathways: a global intent prefix and a
per-layer queryable evidence memory.
\item We show that RIVEN improves FID and retrieval over HERO and adapted
baselines on source-disjoint EgoReReal, and that combining both pathways
outperforms either alone.
\end{itemize}
We will release data, code, and protocol.


\section{Related work}
\label{sec:related}

Large-scale benchmarks have advanced egocentric video understanding:
Ego4D~\cite{Grauman_2022_CVPR} for recognition, anticipation, and social
interaction; Ego-Exo4D~\cite{Grauman_2024_CVPR} for paired first- and third-person views
of skilled activities; EgoSchema~\cite{NEURIPS2023_90ce332a} for long-form video--language
understanding; and EPIC-KITCHENS~\cite{10.1007/978-3-030-01225-0_44} for fine-grained
first-person action recognition. Action anticipation predicts the next action
or its verb/noun constituents from the observed prefix~\cite{Furnari_2019_ICCV,girdhar2021anticipative},
but produces semantic labels rather than a pose sequence or trajectory.

A second line of work estimates or generates the wearer's body motion.
EgoAllo~\cite{Yi_2025_CVPR} recovers body and hand motion in an ego-sensed world;
UniEgoMotion~\cite{Patel_2025_ICCV} unifies reconstruction, forecasting, and
generation in a head-centric diffusion model; EgoTwin~\cite{ICLR2026_3098f616}
jointly generates first-person video and body motion; and
EgoMotion~\cite{hou2026egomotionhierarchicalreasoningdiffusion} maps ego observations and language instructions
to motion with a VLM. EgoAllo reconstructs visible motion; UniEgoMotion and
EgoTwin predict future motion within an ongoing activity; EgoMotion follows an
instruction naming the target. These methods do not address our setting, where
the input ends before reaction onset and contains no sample-specific
description.

Text-to-motion generation~\cite{Guo_2022_CVPR} provides an established
foundation for motion generation. HumanML3D is constructed from AMASS
motion-capture data~\cite{Mahmood_2019_ICCV}, annotated with text, and defines
the 263-dimensional feature and evaluation protocol most methods share. Generative approaches include direct or latent
diffusion~\cite{10416192,tevet2023human,Chen_2023_CVPR},
autoregressive models over vector-quantized
tokens~\cite{Zhang_2023_CVPR,10.1007/978-3-031-72633-0_10} built on
VQ-VAE~\cite{NIPS2017_7a98af17}, masked models~\cite{Guo_2024_CVPR}, and
language-model formulations~\cite{NEURIPS2023_3fbf0c1e}. Recent work improves robustness to linguistic perturbations~\cite{chen2024sato},
stage-dependent semantic conditioning and frequency-aware motion
refinement~\cite{chen2025ant,chen2025freet2m,jia2025luma}, and efficient
spatial--frequency sequence modeling~\cite{gao2026sfm}. Related humanoid
systems translate language into motion references for closed-loop
tracking~\cite{jia2026echo}, use anticipatory joint-intent representations for
streaming control~\cite{jia2026daji}, generate goal-conditioned motion via
flow matching~\cite{fan2026pace}, or improve motion consistency across
paraphrased commands~\cite{chen2026stride}. These approaches generally assume
that the target action or goal is supplied. Our problem instead requires
inferring the reaction from visual context. We reuse the
motion prior (a residual VQ-VAE and a masked--residual transformer) but replace
the text condition with a decision state read from a vision--language model.

Most human reaction synthesis is third-person: InterGen introduces InterHuman
and a diffusion model for two-person interactions~\cite{liang2024intergen}, Inter-X
adds a larger corpus with part-level text~\cite{Xu_2024_CVPR}, and ReGenNet
synthesizes the reacting person's motion from an actor's
motion~\cite{Xu_2024_CVPR_RegenNet}. There, the actor's 3D motion is observed and the
reacting person is not the wearer. Video-driven reaction generation is closer to our setting.
HERO formulates the task and builds ViMo~\cite{Yu_2025_ICCV}: it extracts an
interaction intention with a task-specific encoder trained on reaction data and
combines it with local visual features, which are re-injected during
generation. ViMo mixes real and generated clips, uses motions from other
datasets or a generator, and has no reaction description authored for the clip.
EgoReAct studies online causal egocentric generation with a VQ-VAE and an
autoregressive transformer using a synthetic pipeline~\cite{zhang2026egoreactegocentricvideodriven3d},
and NOUS steers observation and motion representations toward each other on
ViMo~\cite{zhou2026nousvideodriven3dhuman}. These methods establish that video can drive reaction
synthesis, but their supervision is mixed or synthetic, and their condition is
a task-trained interaction feature or a generated description. Complementary research on attribution-based model
representations~\cite{wang-etal-2026-able} illustrates the value of examining
internal input-dependence patterns rather than relying solely on model
outputs. RIVEN instead conditions its generator on hidden representations
from a vision--language model: it reads the decision state at the prompt end, before any answer token,
across layers, and exposes it through two access paths, a global intent prefix
and a per-layer queryable evidence memory.


\section{Method}
\label{sec:method}

Given a pre-reaction clip $V$ and a fixed instruction $P$, RIVEN generates a
body-centered motion sequence $\mathbf{X}$ in the HumanML3D representation, with
the target duration $L$ specified by the protocol. Reaction descriptions are
used for VLM supervision but are not generation inputs.

\begin{figure*}[t]
  \centering
  \includegraphics[width=\linewidth]{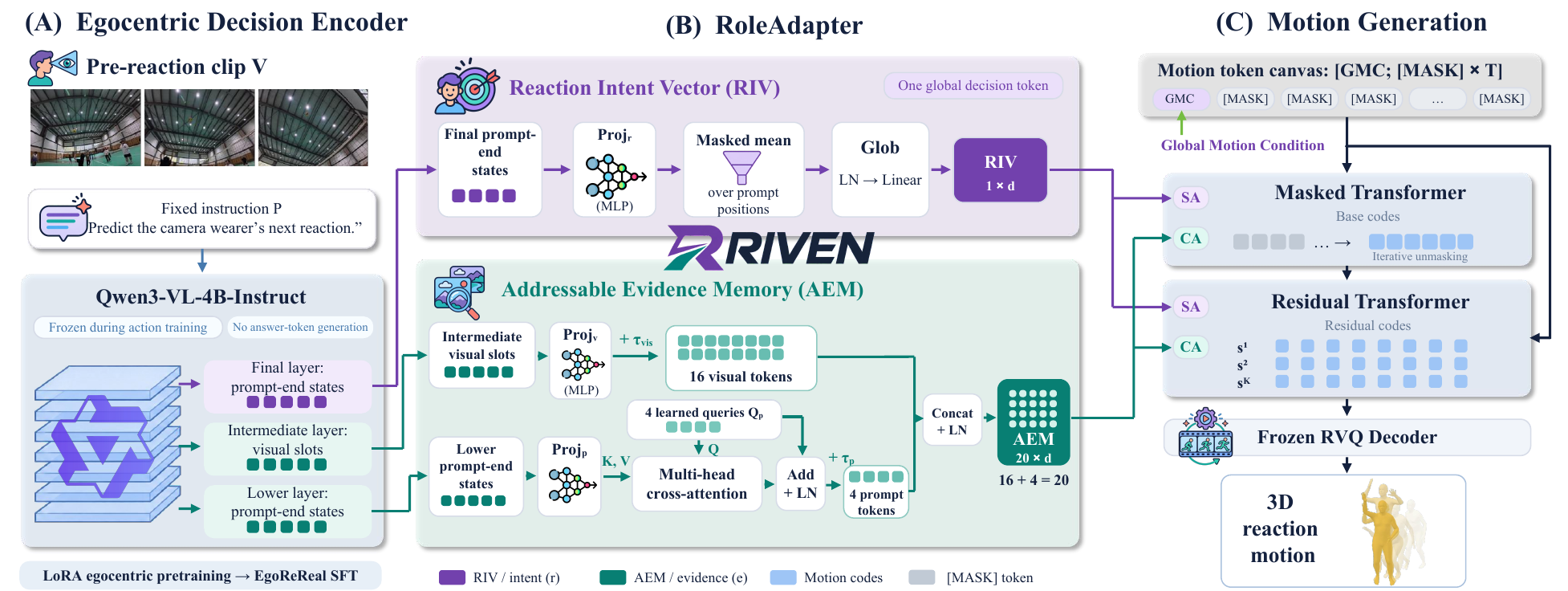}
  \caption{The pipeline of RIVEN. (A)~A frozen Qwen3-VL reads the clip and
  instruction; the RoleAdapter extracts hidden representations from layers
  36, 27, and 18. (B)~The RoleAdapter builds the RIV prefix and the AEM (16
  visual and 4 prompt tokens). (C)~A masked--residual generator fills a canvas,
  and a frozen RVQ decoder reconstructs the reaction.}
  \label{fig:overview}
\end{figure*}

Predicting a reaction requires scene understanding and an estimate of the
wearer's action. RIVEN represents these two aspects through two conditioning
pathways: an action vector and queryable evidence tokens. A vision--language
model (VLM) processes $(V,P)$ and produces hidden states at the prompt end,
before any answer. A RoleAdapter splits these states into the
Reaction Intent Vector (RIV) $\mathbf{r}$, a single global vector used directly
as the condition prefix (\cref{eq:intent}), and the Addressable Evidence Memory
(AEM) $\mathbf{e}$, a set of tokens that are the only cross-attention source for
the motion decoder (\cref{eq:memory}). A residual VQ-VAE defines discrete motion
codes, a masked--residual transformer generates them under
$(\mathbf{r},\mathbf{e})$, and the tokenizer decoder reconstructs the motion
(\cref{fig:overview}).

\subsection{Encoding the egocentric decision state}
\label{sec:method-encoder}

A video encoder summarizes the visible scene, but a reaction also depends on
the wearer's likely action. We use Qwen3-VL-4B-Instruct~\cite{bai2025qwen3vltechnicalreport} and read
its hidden state before it answers, so the representation can link scene evidence to the instruction. The
prompt end contains the video tokens, the instruction, and the assistant header,
but no answer token. We pool the last $N_{\mathrm{prompt}}=16$ valid prompt
positions to form RIV (\cref{eq:intent}).

We cache two sets of hidden states: the \emph{prompt-end states}, the last
$N_{\mathrm{prompt}}=16$ prompt positions after the video tokens, and the
\emph{visual-segment states}, $N_v$ slots, one per temporal segment,
independent of clip length. We cache several layers of both; the RoleAdapter
reads them at different layers.

The main configuration adapts the VLM with low-rank adapters~\cite{hu2022lora}:
egocentric pretraining on 10{,}000 first-person clips with source UIDs disjoint from
EgoReReal, then reaction SFT with plan-and-caption targets. A controlled $2\times2$ experiment holds the RoleAdapter and head fixed and
finds no consistent improvement among base, pretraining, SFT, and both; we
therefore do not attribute the gains to adaptation alone. The VLM is
frozen during action-head training.

\subsection{RoleAdapter: condition decomposition}
\label{sec:method-role}

The RoleAdapter reads RIV from the final prompt-end layer, visual slots at layer
27, and instruction-side prompt states at layer 18; the latter two form AEM.
RIV becomes the prefix token and AEM becomes key--value memory. These layer
choices are a design decision; layer swaps are diagnostic, not evidence for a
semantic layer assignment. Prior work shows that intermediate layers carry
distinct information~\cite{tenney-etal-2019-bert,belrose2025elicitinglatentpredictionstransformers,geva-etal-2023-dissecting,NEURIPS2021_652cf383,Kaduri_2025_CVPR,Jiang_2025_CVPR},
and linear probes confirm that our readouts carry plan and scene information.

Let $\mathbf{H}^{p}_{\ell}\in\mathbb{R}^{N_{\mathrm{prompt}}\times d_{\mathrm{vlm}}}$
be the prompt-end states at layer $\ell$, with $\mathbf{h}^{p}_{t,\ell}$ its
$t$-th row, and let
$\mathbf{H}^{v}_{\ell}\in\mathbb{R}^{N_{v}\times d_{\mathrm{vlm}}}$ be the
visual-slot states; $d_{\mathrm{vlm}}$ is the VLM hidden width.

\noindent \textbf{RIV (Reaction Intent Vector).} We first project the final-layer
prompt-end states, compute their masked mean over valid positions, and map the
pooled representation to the global condition vector:
\begin{equation}
\mathbf{r}
= \operatorname{Glob}\left(
\frac{\sum_{t\in\mathcal{T}}\omega_{t}\,
\operatorname{Proj}_{r}\bigl(\mathbf{h}^{p}_{t,\ell_{r}}\bigr)}
{\sum_{t\in\mathcal{T}}\omega_{t}}
\right)\in\mathbb{R}^{d},
\label{eq:intent}
\end{equation}
where $\mathcal{T}$ is the last $N_{\mathrm{prompt}}=16$ prompt positions,
$\omega_{t}\in\{0,1\}$ masks padding, $\ell_{r}$ is the final layer, and $d$ is
the condition width. $\operatorname{Proj}_{r}$ is a two-layer MLP with an input
LayerNorm and GELU; $\operatorname{Glob}$ consists of a LayerNorm and a linear
layer and produces a single global token. The projection reads only the
prompt-end state, so RIV is not a function of AEM.

\noindent \textbf{AEM (Addressable Evidence Memory).} We build AEM from two
sources:
\begin{equation}
\begin{aligned}
\mathbf{h}^{v}
&= \operatorname{Proj}_{v}\bigl(\mathbf{H}^{v}_{\ell_{v}}\bigr),\\[2pt]
\mathbf{K}_{p}
&= \operatorname{Proj}_{p}\bigl(\mathbf{H}^{p}_{\ell_{p}}\bigr),\\[2pt]
\mathbf{p}
&= \operatorname{LN}\bigl(
\operatorname{MHA}(\mathbf{Q}_{p}, \mathbf{K}_{p}, \mathbf{K}_{p})+\mathbf{Q}_{p}
\bigr),\\[2pt]
\mathbf{e}
&= \operatorname{LN}\bigl(
[\mathbf{h}^{v}+\boldsymbol{\tau}_{\mathrm{vis}};\;
\mathbf{p}+\boldsymbol{\tau}_{p}]\bigr),
\end{aligned}
\label{eq:memory}
\end{equation}
where $\mathbf{h}^{v}\in\mathbb{R}^{N_{v}\times d}$,
$\mathbf{K}_{p}\in\mathbb{R}^{|\mathcal{T}|\times d}$,
$\mathbf{p}\in\mathbb{R}^{N_{q}\times d}$, and
$\mathbf{e}\in\mathbb{R}^{(N_{v}+N_{q})\times d}$;
$\mathbf{H}^{v}_{\ell_{v}}$ are the $N_{v}$ visual slots at layer $\ell_{v}$,
and $\mathbf{Q}_{p}\in\mathbb{R}^{N_{q}\times d}$ are learnable
instruction-side queries that attend to the prompt-end states, with a residual
connection from the queries. $\mathbf{K}_{p}$ serves as both keys
and values. $\operatorname{Proj}_{v}$ and $\operatorname{Proj}_{p}$ have the
same form as $\operatorname{Proj}_{r}$; $\operatorname{LN}$ is layer
normalization, $\operatorname{MHA}$ multi-head attention, and $[\,;\,]$
concatenation along the token dimension. Type embeddings
$\boldsymbol{\tau}_{\mathrm{vis}}$ and $\boldsymbol{\tau}_{p}$ distinguish
visual from instruction-side tokens.

RIV comes from the final prompt-end layer and is used directly as the prefix
$\mathbf{c}$; AEM combines the visual and prompt states and remains key--value
memory at every decoding layer. RIV and AEM have no direct cross-branch
dependencies: neither is computed from the other. Their information is combined
only in the decoder, which reads the prefix through self-attention and the
memory through cross-attention. The ablations and probes below show that both
contribute, with AEM carrying more scene evidence and RIV affecting distribution
quality more when removed.

\noindent \textbf{Conditioning.} The prefix $\mathbf{c}=\mathbf{r}$ is a single
token prepended to the motion sequence and visible to every self-attention
layer; $\mathbf{e}$ is key--value memory that motion tokens cross-attend
to~\cite{NEURIPS2022_960a172b}. $\mathbf{c}$ is fixed during decoding while
$\mathbf{e}$ remains available at every step. During training, each branch is
independently replaced by its learned null with probability
$p_{\mathrm{d}}=0.1$, so single-branch ablations stay within the training
distribution; the full condition is used at inference.

\subsection{Motion code modeling}
\label{sec:method-motion}

The tokenizer represents each motion with a base code sequence and residual
code sequences; the action head predicts the base level with a masked
transformer and the residual levels with a residual transformer.

\noindent \textbf{Residual motion tokenization.} The tokenizer maps motion to a
short discrete code for masked generation. Let
$\mathbf{Z}=\operatorname{Enc}(\mathbf{X})\in\mathbb{R}^{T\times d_z}$ with
$T=\lfloor L/4\rfloor$. We use a residual VQ-VAE~\cite{Yu_2025_ICCV} built on
VQ-VAE~\cite{NIPS2017_7a98af17}: each level quantizes the residual left by the
previous one, the first level captures the dominant structure, and later levels
add quantization detail; each level gives a code sequence
$\mathbf{s}^{k}\in\{1,\dots,|\mathcal{C}_{k}|\}^{T}$. We initialize the
tokenizer from a HumanML3D prior, adapt it to EgoReReal, and freeze it while
the action head trains; the difference from random initialization is within
seed variation.

\noindent \textbf{Masked--residual code generation.} The action head generates
the motion code conditioned on $(\mathbf{r},\mathbf{e})$ with a MoMask-style
masked--residual design~\cite{Guo_2024_CVPR}: a masked transformer for the base
level and a residual transformer for higher levels. The masked transformer uses
bidirectional context rather than autoregressive decoding, allowing it to
generate variable-length motions.
At inference, we start from $T$ \texttt{[MASK]} tokens and iteratively predict
in parallel with remasking; the base transformer keeps the most probable
predictions and re-masks the rest, and the residual transformer generates higher
levels serially. The target duration is supplied separately and is not part of
the condition vector; we use conditional sampling without classifier-free guidance~\cite{ho2022classifierfreediffusionguidance}
(scale 1).


\section{Dataset}
\label{sec:dataset}

\begin{figure}[t]
\centering
\includegraphics[width=\columnwidth]{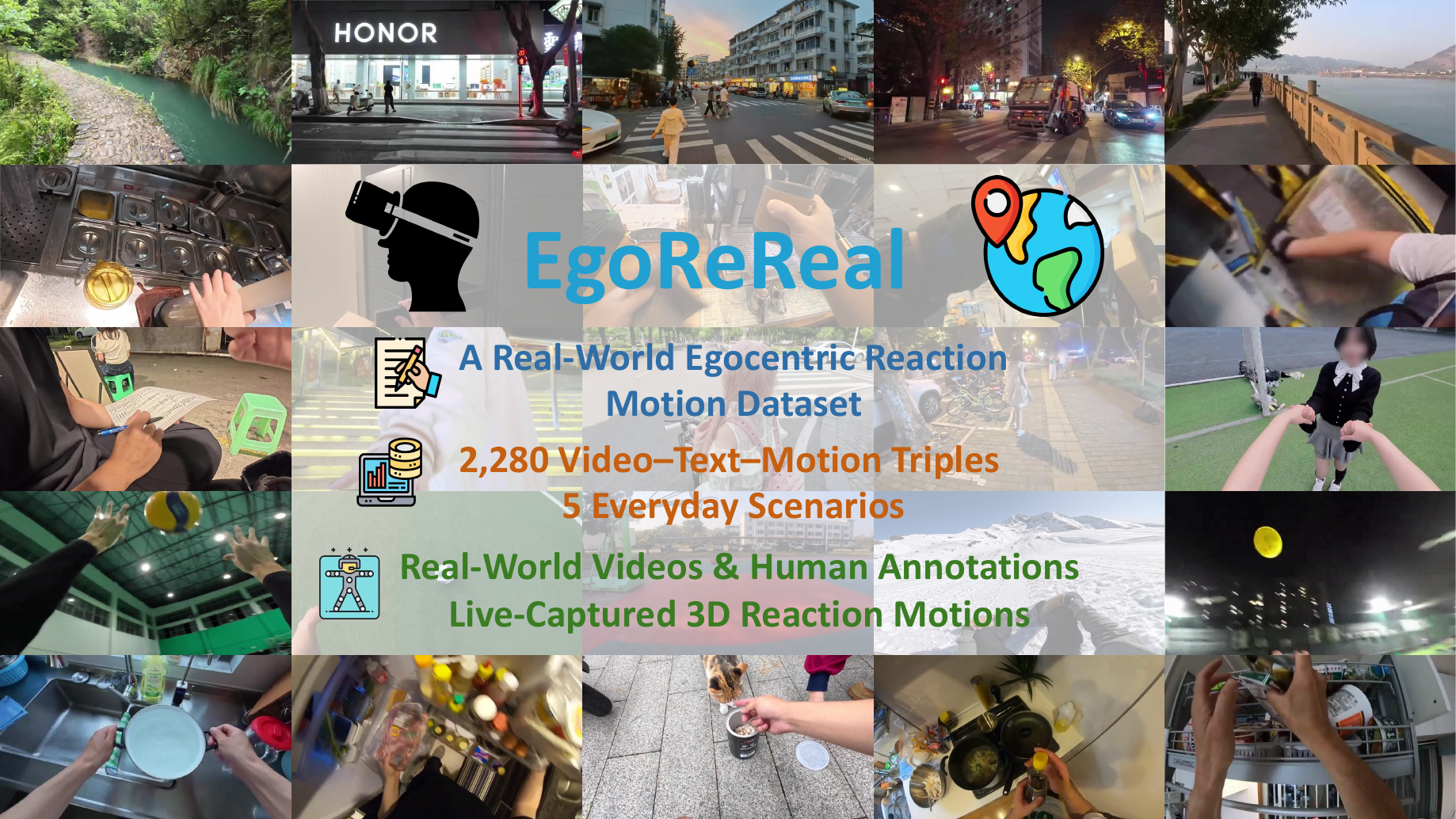}
\caption{EgoReReal at a glance: frames from the five scenario categories. Each
clip is real first-person footage ending before the reaction, paired with a
human-authored description and a reenacted 3D reaction; 2{,}280
triples from 754 source groups.}
\label{fig:dataset-gallery}
\end{figure}

EgoReReal (Egocentric Reaction in the Real World) contains \textbf{2{,}280}
video--text--motion triples~(\cref{fig:dataset-gallery}). Each clip ends before the reaction and is paired
with a human-written reaction description and motion captured from a
reenactment of the described response; evaluation and baselines are in Sec.~5.

\subsection{Task and protocol}
\label{sec:bench-task}

The input is a real first-person clip ending before the reaction plus a fixed
instruction. The output is a motion sequence
$\mathbf{X}\in\mathbb{R}^{L\times D}$ on a 22-joint
skeleton~\cite{Guo_2022_CVPR}, represented in a body-centered coordinate
frame using HumanML3D rather than in the camera frame. The protocol supplies the
reference duration $L$ to all compared methods; reaction descriptions are never
generation inputs.

\subsection{Collection and annotation}
\label{sec:bench-collection}

Videos come from Ego4D~\cite{Grauman_2022_CVPR}, Bilibili, YouTube, and annotator
uploads. An initial Qwen3-VL screening retained 2{,}310 of 3{,}449 candidate
videos. The release contains 2{,}280 clips; clips sharing an original video link or an
Ego4D segment form one source group. Clips cover five categories: A outdoor navigation, B service
work, C social interaction, D sports, E daily life; the reacting person is the
wearer.

\begin{figure*}[t]
\centering
\includegraphics[width=\linewidth]{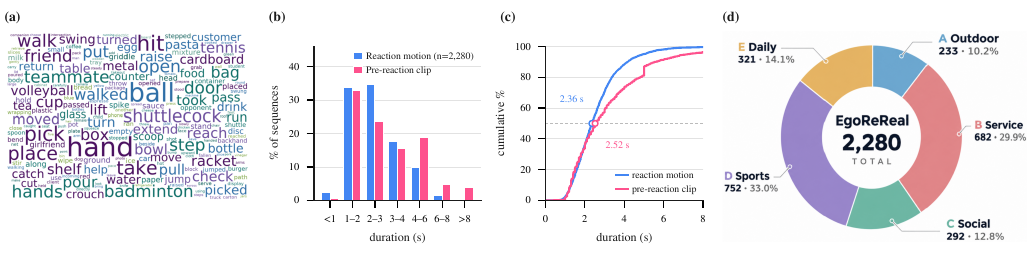}
\caption{Dataset statistics. (a)~Word cloud of the English reaction annotations.
(b)~Duration distributions of reaction motions and pre-reaction clips (2{,}280
triples). (c)~Cumulative distributions up to 8\,s; dots mark the medians
(2.36\,s for motion and 2.52\,s for clips). (d)~Category
composition; each leader gives the category, its clip count, and its share of
the 2{,}280, and the center gives the dataset name and the total.}
\label{fig:dataset-stats}
\end{figure*}

Annotators trim each video to end immediately before reaction onset; the
resulting clips are 0.3--14.9\,s long. Using only pre-reaction frames, they
describe the whole-body reaction the wearer is most likely to perform. Five reviewers check trigger
visibility, timing consistency, and use of only pre-reaction information. Each
description has an English translation reviewed before training and retrieval
(\cref{fig:dataset-stats}a). All 2{,}280 triples have motion and text. The
release includes source-video links and clip start/end timestamps, not the video
files; users obtain footage from the source platforms under their
terms of use. The release is accompanied by licensing terms, consent
documentation, and a takedown protocol.

Five trained performers watched each clip and read its description, then
reenacted the reaction while their motion was captured with a PICO 4 Ultra
headset and three PICO Motion Trackers (waist and both feet). The PICO Body
Tracking SDK outputs an estimated 24-joint skeleton at $\sim$90\,Hz; these
joints are estimated rather than 24 directly measured markers. The captured motion is a
reenactment of the annotated reaction, not a recording of the original wearer's
subsequent movement. Sequences are retargeted to 29 DoF with GMR~\cite{11697263}, converted to
a 22-joint SMPL-22~\cite{SMPL:2015}/HumanML3D skeleton, resampled at
20\,fps, and canonicalized at the first frame (root at origin, floor at zero,
forward $-z$). Motion is capped at 88 frames (4.4\,s); captured reactions average
51.8 frames (2.59\,s) and total 1.64\,h. No motion is selected from a public
library or synthesized.

\subsection{Statistics}
\label{sec:bench-stats}

\Cref{tab:dataset-composition} gives the composition: service work and sports
account for 62.9\% of clips, and mean motion length ranges from 1.91 to
3.51\,s.

\begin{table}[t]
\centering
\small
\setlength{\tabcolsep}{3pt}
\caption{Composition of EgoReReal. Motion and clip durations are means over the
2{,}280 triples.}
\label{tab:dataset-composition}
\begin{adjustbox}{max width=\linewidth}
\begin{tabular}{@{}lrrrr@{}}
\toprule
Category & Clips & \% & Motion (s) & Clip (s) \\
\midrule
A Outdoor navigation & 233 & 10.2 & 3.51 & 4.31 \\
B Service work       & 682 & 29.9 & 2.98 & 2.59 \\
C Social interaction & 292 & 12.8 & 2.96 & 3.24 \\
D Sports             & 752 & 33.0 & 1.91 & 2.99 \\
E Daily life         & 321 & 14.1 & 2.34 & 4.06 \\
\midrule
Total                & 2{,}280 & 100.0 & 2.59 & 3.19 \\
\bottomrule
\end{tabular}
\end{adjustbox}
\end{table}

Reactions are short: 96.3\% of clips are under 8\,s, with medians of
2.36\,s (motion) and 2.52\,s (clip). Unlike long-horizon anticipation,
the model must read the immediate scene.


\section{Experiments}
\label{sec:experiments}

\newcommand{\NumTriples}{2{,}280}
\newcommand{\NumSources}{754}
\newcommand{\NumTrain}{1{,}854}
\newcommand{\NumVal}{213}
\newcommand{\NumTest}{213}
\newcommand{\NumSft}{1{,}854}
\newcommand{\SeedsRiven}{3}
\newcommand{\SeedsHeroNous}{3}
\newcommand{\SeedsTtwoM}{3}
\newcommand{\MainEpochs}{200}
\newcommand{\HeroBudget}{200}
\newcommand{\NousBudget}{200}
\newcommand{\VqSteps}{3{,}000}
\newcommand{\PtSamples}{10{,}000}
\newcommand{\SftEpochs}{3}
\newcommand{\SamplesQuery}{15}
\newcommand{\BaseSteps}{18}
\newcommand{\ResSteps}{5}
\newcommand{\RivenFid}{--}
\newcommand{\RivenFidStd}{--}
\newcommand{\RivenRten}{--}
\newcommand{\RivenRtenStd}{--}
\newcommand{\HeroFid}{--}
\newcommand{\HeroRten}{--}
\newcommand{\NousFid}{--}
\newcommand{\NousRten}{--}
\newcommand{\FidGainNous}{--}
\newcommand{\FidGainNousExact}{--}
\newcommand{\FidGainNousCILow}{--}
\newcommand{\FidGainNousCIHigh}{--}
\newcommand{\RtenGainNous}{--}
\newcommand{\RtenGainNousCILow}{--}
\newcommand{\RtenGainNousCIHigh}{--}
\newcommand{\RtenGainHero}{--}
\newcommand{\FidGainHero}{--}
\newcommand{\CondFidDelta}{--}
\newcommand{\PriorRtenDrop}{--}
\newcommand{\SourceSwapDrop}{--}
\newcommand{\VisualOnlyDrop}{--}
\newcommand{\GtFloor}{--}
\newcommand{\VlmVsTcPp}{--}
\newcommand{\AemNullPp}{--}
\newcommand{\RivNullPp}{--}
\newcommand{\RoleAdapterPp}{--}
\newcommand{\BlankRten}{--}
\newcommand{\ShuffleRten}{--}
\newcommand{\HumanN}{32}
\newcommand{\HumanClips}{50}
\newcommand{\HumanICC}{--}
\newcommand{\WinHero}{--}
\newcommand{\WinNous}{--}
\newcommand{\TrainableM}{--}
\newcommand{\TrainGpuH}{--}
\newcommand{\InferS}{--}
\newcommand{\PlanFull}{--}
\newcommand{\PlanNoRiv}{--}
\newcommand{\PlanNoAem}{--}
\newcommand{\HandFull}{--}
\newcommand{\HandNoRiv}{--}
\newcommand{\HandNoAem}{--}
\newcommand{\HandGt}{--}
\newcommand{\SingleRefRten}{--}
\newcommand{\AnyOfThreeRten}{--}
\newcommand{\HeroAnyOfThree}{--}
\newcommand{\NousAnyOfThree}{--}
\newcommand{\RivenDiv}{--}
\newcommand{\GtDiv}{--}
\newcommand{\RivenMM}{--}
\newcommand{\GtMM}{--}
\newcommand{\NousMM}{--}
\newcommand{\HeroMM}{--}
\newcommand{\RtenTwoHundred}{--}
\newcommand{\RtenFiveHundred}{--}
\newcommand{\ScaleRivenLow}{--}
\newcommand{\ScaleRivenHigh}{--}
\newcommand{\ScaleTcLow}{--}
\newcommand{\ScaleTcHigh}{--}

\subsection{Experimental setup}
\label{sec:exp-setup}

\noindent \textbf{Protocol.} \label{sec:bench-split}
We use a fixed, source-disjoint split with 1{,}854 training, 213 validation, and
213 test clips, drawn from 603, 74, and 77 source groups, respectively, so
validation and test clips come from sources absent from training. All
experiments on EgoReReal in this paper use this single split.

\noindent \textbf{Metrics.} We compute R-Precision (R) and FID with a shared
evaluator initialized from the official HumanML3D text--motion
model~\cite{Guo_2022_CVPR,Petrovich_2023_ICCV} and adapted on TRAIN; its checkpoint is selected
on VAL by R@3, and TEST is never used for selection. R is computed per sample
and averaged over the $S=15$ samples: each sample is ranked against one positive
and 31 source-excluded negatives, with 20 draws from fixed pools shared by all
methods. FID~\cite{NIPS2017_8a1d6947} uses all 15 samples: for each sample index
it compares the generated and GT embedding distributions after cropping to the
shorter length, then averages the 15 values. No oracle or GT-based sample
selection is used. Both are comparable only within this evaluator. We test
significance with a source-clustered paired bootstrap (10{,}000 resamples). We also report a tokenizer reconstruction floor: GT motion encoded/decoded by
each tokenizer alone, with no condition, head, or sampling.

\noindent \textbf{Baselines.} \label{sec:bench-baselines}
We compare with HERO~\cite{Yu_2025_ICCV} and NOUS~\cite{zhou2026nousvideodriven3dhuman}, both retrained on
EgoReReal, and five text-to-motion methods (MDM~\cite{tevet2023human},
MLD~\cite{Chen_2023_CVPR}, T2M-GPT~\cite{Zhang_2023_CVPR},
BAMM~\cite{10.1007/978-3-031-72633-0_10}, MoMask~\cite{Guo_2024_CVPR}) using HERO's
512-D TC-CLIP video features as the condition. Heads are trained from scratch;
tokenizers are initialized from HumanML3D and adapted on EgoReReal (MDM has
none). All methods, including ablations, are trained for 200 epochs. RIVEN uses the VAL R@3-best checkpoint; baselines use their native checkpoints;
no method uses TEST for checkpoint selection. All methods generate to the
reference reaction duration, and TEST is evaluated once. NOUS adds a
reaction-category prototype loss; no other method uses category labels. Mean $\pm$ SD over \SeedsRiven{} model seeds, each averaging three evaluator seeds.

\noindent \textbf{Implementation details.} RIVEN uses
Qwen3-VL-4B-Instruct~\cite{bai2025qwen3vltechnicalreport} with 16 frames per clip; the adapter is
pretrained on 10{,}000 egocentric clips, fine-tuned with plan-and-caption targets,
then frozen; the action head is trained for \MainEpochs{} epochs. The RVQ is
HumanML3D-initialized and adapted for \VqSteps{} steps; inference uses
\BaseSteps{} base and \ResSteps{} residual steps with $S=\SamplesQuery$ and no
reranking. EgoReAct~\cite{zhang2026egoreactegocentricvideodriven3d} is excluded because its code,
models, and data were unavailable and its protocol differs.

\begin{table*}[t]
\centering
\small
\setlength{\tabcolsep}{4pt}
\caption{Comparison on the unseen-source TEST split. FID and R are
mean$\pm$SD over three model seeds (three evaluator seeds each); Reference self-retrieval R@3 is 0.601 (random 9.4\%) and the captured reference (GT) motions have Diversity
18.92. Shaded
cells: best per column; T2M-GPT stochastic sampling.}
\label{tab:main}
\begin{tabularx}{\linewidth}{@{}l*{5}{>{\raggedleft\arraybackslash}X}@{}}
\toprule
Method & FID$\downarrow$ & \multicolumn{3}{c}{R-Precision$\uparrow$} & Diversity$\rightarrow$ \\
\cmidrule{3-5}
 & & R@1 & R@2 & R@3 & \\
\midrule
\multicolumn{6}{@{}l}{\emph{Text-to-motion baselines, adapted with a video condition}} \\
MDM & 57.37\,$\pm$\,11.05 & 0.081\,$\pm$\,0.005 & 0.151\,$\pm$\,0.015 & 0.215\,$\pm$\,0.024 & 11.01 \\
MLD & 73.06\,$\pm$\,2.61 & 0.039\,$\pm$\,0.004 & 0.074\,$\pm$\,0.006 & 0.109\,$\pm$\,0.007 & 10.33 \\
T2M-GPT & 21.60\,$\pm$\,4.10 & 0.134\,$\pm$\,0.008 & 0.228\,$\pm$\,0.012 & 0.303\,$\pm$\,0.010 & 14.70 \\
BAMM & 14.97\,$\pm$\,2.31 & 0.044\,$\pm$\,0.002 & 0.086\,$\pm$\,0.003 & 0.127\,$\pm$\,0.005 & 16.54 \\
MoMask & 36.64\,$\pm$\,7.70 & 0.050\,$\pm$\,0.008 & 0.096\,$\pm$\,0.014 & 0.139\,$\pm$\,0.018 & 17.43 \\
\midrule
\multicolumn{6}{@{}l}{\emph{Video-driven reaction baselines}} \\
HERO & 9.17\,$\pm$\,1.88 & 0.152\,$\pm$\,0.006 & 0.255\,$\pm$\,0.007 & 0.339\,$\pm$\,0.010 & 16.41 \\
NOUS & 6.48\,$\pm$\,1.55 & 0.181\,$\pm$\,0.010 & 0.309\,$\pm$\,0.008 & 0.410\,$\pm$\,0.005 & 19.00 \\
\midrule
RIVEN & \bestmetric{2.52}\,$\pm$\,0.61 & \bestmetric{0.198}\,$\pm$\,0.008 & \bestmetric{0.325}\,$\pm$\,0.007 & \bestmetric{0.419}\,$\pm$\,0.006 & 18.28 \\
\bottomrule
\end{tabularx}

\end{table*}

\subsection{Main results}
\label{sec:exp-main}

\noindent \textbf{Comparison on unseen sources.} \cref{tab:main} reports the
main comparison. RIVEN obtains the lowest FID (2.52) and the highest
R@1--R@3. NOUS is the strongest baseline in both FID and retrieval, but the
retrieval margins are small; a source-clustered paired bootstrap gives
$+4.6$ points on R@1 against HERO. In category-wise R@2, RIVEN leads in A/B/E,
is slightly below HERO
in C, and trails NOUS in D. The gap to NOUS is much larger in FID than in
R@1--R@3, so the condition mainly improves the motion distribution rather than
the ranking among $S=15$ samples.

\begin{figure}[t]
\centering
\includegraphics[width=0.72\linewidth]{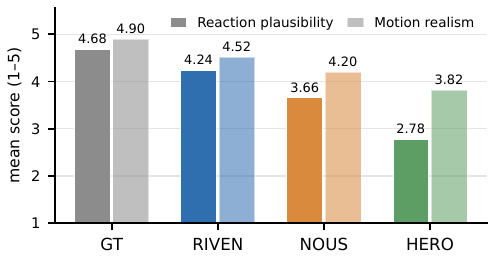}
\caption{Blind human study on 50 held-out clips: mean 1--5 ratings for
plausibility and realism over ten raters; identities are hidden and the
reference is the captured reenactment.}
\label{fig:userstudy}
\end{figure}

\noindent \textbf{User study.} In a blind study on 50 held-out clips, ten
participants rated RIVEN, NOUS, HERO, and the reference for plausibility and
realism (\cref{fig:userstudy}). RIVEN obtains 4.24 (plausibility) and 4.52 (realism),
above both baselines and below the captured reference. Differences from HERO
are significant ($p<0.001$); against NOUS, the plausibility gain is significant
($p<0.001$) and realism is marginal.

\begin{figure*}[t]
\centering
\includegraphics[width=0.79\linewidth]{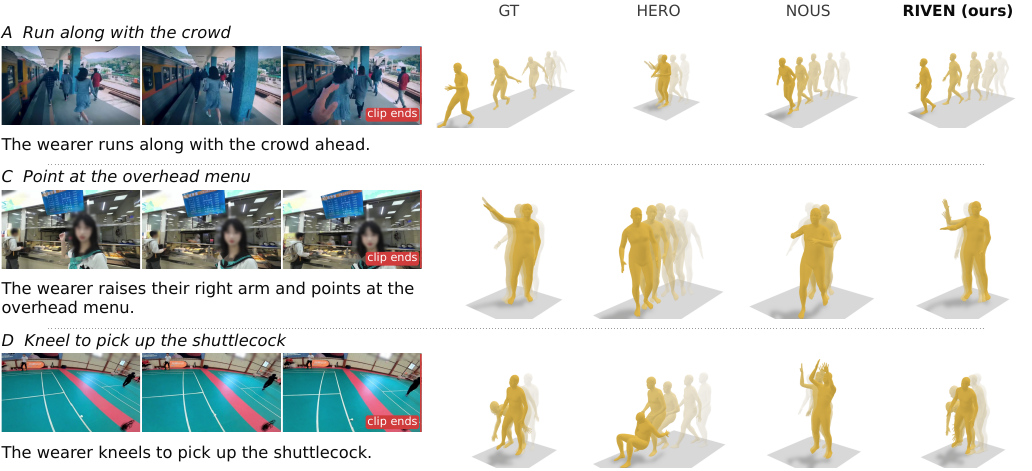}
\caption{Qualitative comparison. Each row: frames before the reaction, then
the reactions from GT, HERO, NOUS, and RIVEN; trails are color-coded by time.
Each example shows the first of the $S=15$ generated samples, without
selection. Faces and subtitles are masked.}
\label{fig:qualitative}
\end{figure*}

\noindent \textbf{Qualitative comparison.} \cref{fig:qualitative} shows three
test clips. RIVEN runs with the crowd, raises the right arm at the menu, and
bends down for the shuttlecock; HERO stays near the start with both arms down;
NOUS leans forward and raises both arms overhead.

\subsection{Ablation study}
\label{sec:exp-interface}

Comparisons below fix the motion prior, budget, seeds, and validation selection.
All architecture and readout choices, including the layer and pooling
configuration, were made on VAL before TEST was evaluated; the TEST ablations
are post-hoc diagnostics and were not used for selection.

\noindent \textbf{Condition source: hidden state versus generated text.} We compare two conditions with the same videos, VLM, tokenizer, generator,
budget, and selection. RIVEN reads the prompt-end hidden state. In the explicit arm, the
same VLM generates the reaction description, a frozen CLIP encodes it, and a
text-conditioned head is trained with the same architecture and budget. FID
rises from 2.52 to 3.01 and R@1--R@3 fall, with all three seeds agreeing. The
explicit arm costs 1{,}751\,ms/clip against 379\,ms for RIVEN, mostly decoding.
The hidden state preserves decision information that the caption loses, without
requiring text generation.

\begin{table}[t]
\centering
\caption{Condition-interface ablation on unseen TEST (200 epochs,
$S=\SamplesQuery$). Rows share the RoleAdapter, tokenizer, head, and budget;
branch removal nulls a branch at inference, while single-channel rows retrain
with the other branch null. Mean$\pm$SD over three seeds.}
\label{tab:ablation}
\footnotesize
\setlength{\tabcolsep}{2pt}
\begin{adjustbox}{max width=\linewidth}
\begin{tabular}{lrrrr}
\toprule
Variant & FID$\downarrow$ & \multicolumn{3}{c}{R-Precision$\uparrow$} \\
\cmidrule{3-5}
 & & R@1 & R@2 & R@3 \\
\midrule
Full & \bestmetric{2.52}\,$\pm$\,0.61 & \bestmetric{0.198}\,$\pm$\,0.008 & \bestmetric{0.325}\,$\pm$\,0.007 & \bestmetric{0.419}\,$\pm$\,0.006 \\
\midrule
\multicolumn{5}{@{}l}{\emph{Branch removal (null)}} \\
w/o RIV & 3.53\,$\pm$\,0.49 & 0.186\,$\pm$\,0.003 & 0.308\,$\pm$\,0.004 & 0.401\,$\pm$\,0.007 \\
w/o AEM & 3.19\,$\pm$\,0.71 & 0.176\,$\pm$\,0.003 & 0.292\,$\pm$\,0.006 & 0.384\,$\pm$\,0.008 \\
w/o both & 39.68\,$\pm$\,22.36 & 0.046\,$\pm$\,0.003 & 0.093\,$\pm$\,0.005 & 0.138\,$\pm$\,0.006 \\
\midrule
\multicolumn{5}{@{}l}{\emph{Single channel (retrained)}} \\
AEM only & 3.38\,$\pm$\,1.25 & 0.188\,$\pm$\,0.001 & 0.308\,$\pm$\,0.004 & 0.401\,$\pm$\,0.006 \\
RIV only & 3.66\,$\pm$\,0.59 & 0.187\,$\pm$\,0.004 & 0.307\,$\pm$\,0.005 & 0.398\,$\pm$\,0.009 \\
\bottomrule
\end{tabular}
\end{adjustbox}

\end{table}

\noindent \textbf{Interface and branches.} \cref{tab:ablation} reports the
condition-interface ablation. Removing either branch degrades both FID and
retrieval, and retrained single-channel variants remain worse than the full
interface; each branch carries information but neither matches the full
condition. The two channels act differently: removing RIV degrades FID more,
while removing AEM lowers retrieval more. Removing both collapses performance,
so the interface is not a regularizer and neither branch is redundant.

\noindent \textbf{Roles of RIV and AEM.} Both pathways are needed; we test what
each contributes. On same-source/different-plan pairs, swapping RIV shifts the
direction score only marginally ($p=0.077$) while overall scores are unchanged.
On same-plan/different-source pairs, swapping AEM moves the continuous profile
toward the new evidence ($p<0.001$). Linear probes decode plan fields and
reaction categories from both channels. A stage-wise intervention shows that
base-stage removal lowers R@1 by about 13 points, whereas residual-stage removal
changes it by only about 1.5 points. These results suggest RIV carries a
directional intent signal, while AEM consistently carries addressable scene
evidence.

\begin{table}[t]
\centering
\caption{Readout-layer ablation on unseen TEST (200 epochs, $S=\SamplesQuery$).
Rows share the tokenizer, head, and budget; only the readout layer changes.
Mean$\pm$SD over three seeds.}
\label{tab:layers}
\footnotesize
\setlength{\tabcolsep}{1pt}
\begin{adjustbox}{max width=\linewidth}
\begin{tabular}{lrrrr}
\toprule
Variant & FID$\downarrow$ & R@1$\uparrow$ & R@2$\uparrow$ & R@3$\uparrow$ \\
\midrule
Full (36 / 27+18) & \bestmetric{2.52}\,$\pm$\,0.61 & 0.198\,$\pm$\,0.008 & 0.325\,$\pm$\,0.007 & 0.419\,$\pm$\,0.006 \\
RIV @ 27 & 2.82\,$\pm$\,0.76 & \bestmetric{0.205}\,$\pm$\,0.006 & \bestmetric{0.332}\,$\pm$\,0.005 & \bestmetric{0.430}\,$\pm$\,0.006 \\
RIV @ 18 & 3.34\,$\pm$\,0.85 & 0.192\,$\pm$\,0.002 & 0.316\,$\pm$\,0.003 & 0.412\,$\pm$\,0.004 \\
AEM @ 18 & 3.11\,$\pm$\,0.36 & 0.186\,$\pm$\,0.012 & 0.315\,$\pm$\,0.009 & 0.415\,$\pm$\,0.008 \\
AEM @ 36 & 3.40\,$\pm$\,1.27 & 0.195\,$\pm$\,0.011 & 0.325\,$\pm$\,0.012 & 0.422\,$\pm$\,0.009 \\
\bottomrule
\end{tabular}
\end{adjustbox}

\end{table}

\noindent \textbf{Readout-layer sensitivity.} We read RIV from the final layer
because it is the last state before the answer; \cref{tab:layers} tests this
choice. Alternative layers, pooling rules, the number of plan queries, and the
visual-token count~\cite{10.1007/978-3-031-73004-7_2} change FID by at most about
0.9 and R@2 by about one point; some alternatives improve retrieval but worsen
FID. Prioritizing distribution quality, we use the
final/intermediate/lower configuration. The exact layer index is a design
choice, not the source of the gain.

\subsection{Controls against confounds}
\label{sec:exp-confound}

\noindent \textbf{Tokenizer.} RIVEN's FID remains 1.34 above its 1.18 floor
(HERO/NOUS: 0.24). To control for tokenization, we also evaluate RIVEN with the HERO/NOUS
tokenizer; it achieves FID 2.08, versus 6.48 for NOUS on the same tokenizer.

\noindent \textbf{Condition source.} The condition comes from Qwen3-VL rather
than a task-trained video encoder. To check whether VLM adaptation matters, we
hold the RoleAdapter and motion head fixed and vary only the VLM stage: base
Qwen, egocentric pretraining, reaction SFT, and both span FID 2.52--4.01 with
no reliable separation. Base Qwen is already a strong video condition, and
PT+SFT and SFT-only are nearly identical. Replacing Qwen with HERO's TC-CLIP video encoder in the same
interface raises FID to 3.32 with comparable retrieval; Qwen lowers FID by 0.80
across all three seeds.

Taken together, the controls trace the gain to the conditioning interface rather
than to the tokenizer or to VLM adaptation. The retrieval margin over NOUS is
small, so we do not claim a decisive ranking advantage there.

\section{Conclusion}
\label{sec:conclusion}

\begin{samepage}
EgoReReal provides 2{,}280 first-person video--text--motion triples with captured
reactions. RIVEN conditions on a Reaction Intent Vector and an Addressable Evidence Memory
read from a VLM's decision state, improving FID and R@1--R@3 over HERO and
adapted baselines. Scale and the
single-step, open-loop setting are the main limitations. Next is multi-step closed-loop reaction,
where actions feed back into perception; the longer-term goal is online embodied decision-making under
latency and safety constraints.
\end{samepage}

{
    \small
    \setlength{\bibsep}{0pt plus 0.25pt}
    \bibliographystyle{ieeenat_fullname}
    \bibliography{refs}
}

\label{document:main_end}
\maketitlesupplementary
\phantomsection
\label{document:supplement_start}
\appendix
\section*{Main comparison with the captured reference}
\label{sec:supp-main-gt}

The main comparison is repeated at the front so that the captured reference is
visible alongside the methods. The generated-method rows are identical to
Table~2 of the main paper. The GT row is a reference, not a competing method.

\begin{table*}[t]
\centering
\small
\setlength{\tabcolsep}{4pt}
\caption{Main comparison repeated with the captured reference (GT) as a row.
Generated-method rows are identical to Table~2 of the main paper. FID is not
reported for the captured reference, as it would amount to a self-comparison of
the reference distribution. GT R@1--R@3 are self-retrieval
values under the same 32-pool protocol (mean $\pm$ SD over three evaluator
seeds), and GT Diversity uses the same 512-D embedding. The GT row is a
reference, not a competing method. Tokenizer reconstruction floors are in
Table~\ref{tab:supp-floors}.}
\label{tab:supp-main-gt}
\begin{tabularx}{\textwidth}{@{}l*{5}{>{\raggedleft\arraybackslash}X}@{}}
\toprule
Method & FID$\downarrow$ & \multicolumn{3}{c}{R-Precision$\uparrow$} & Diversity$\rightarrow$ \\
\cmidrule{3-5}
 & & R@1 & R@2 & R@3 & \\
\midrule
\multicolumn{6}{@{}l}{\emph{Text-to-motion baselines, adapted with a video condition}} \\
MDM & 57.37\,$\pm$\,11.05 & 0.081\,$\pm$\,0.005 & 0.151\,$\pm$\,0.015 & 0.215\,$\pm$\,0.024 & 11.01 \\
MLD & 73.06\,$\pm$\,2.61 & 0.039\,$\pm$\,0.004 & 0.074\,$\pm$\,0.006 & 0.109\,$\pm$\,0.007 & 10.33 \\
T2M-GPT & 21.60\,$\pm$\,4.10 & 0.134\,$\pm$\,0.008 & 0.228\,$\pm$\,0.012 & 0.303\,$\pm$\,0.010 & 14.70 \\
BAMM & 14.97\,$\pm$\,2.31 & 0.044\,$\pm$\,0.002 & 0.086\,$\pm$\,0.003 & 0.127\,$\pm$\,0.005 & 16.54 \\
MoMask & 36.64\,$\pm$\,7.70 & 0.050\,$\pm$\,0.008 & 0.096\,$\pm$\,0.014 & 0.139\,$\pm$\,0.018 & 17.43 \\
\midrule
\multicolumn{6}{@{}l}{\emph{Video-driven reaction baselines}} \\
HERO & 9.17\,$\pm$\,1.88 & 0.152\,$\pm$\,0.006 & 0.255\,$\pm$\,0.007 & 0.339\,$\pm$\,0.010 & 16.41 \\
NOUS & 6.48\,$\pm$\,1.55 & 0.181\,$\pm$\,0.010 & 0.309\,$\pm$\,0.008 & 0.410\,$\pm$\,0.005 & 19.00 \\
\midrule
RIVEN & \bestmetric{2.52}\,$\pm$\,0.61 & \bestmetric{0.198}\,$\pm$\,0.008 & \bestmetric{0.325}\,$\pm$\,0.007 & \bestmetric{0.419}\,$\pm$\,0.006 & 18.28 \\
\midrule
GT (captured reference) & --- & 0.307\,$\pm$\,0.015 & 0.477\,$\pm$\,0.015 & 0.601\,$\pm$\,0.011 & 18.92 \\
\bottomrule
\end{tabularx}
\end{table*}


\section{Method details}
\label{sec:supp-method}

\subsection{Condition encoder and adaptation}
\label{sec:supp-method-encoder}

The VLM is adapted with low-rank adapters (LoRA)~\cite{hu2022lora} in two stages. \emph{Egocentric
pretraining} (PT) uses Qwen3-VL-4B-Instruct~\cite{bai2025qwen3vltechnicalreport} and 10{,}000 first-person clip--text records drawn from nine
manifest families. \Cref{tab:pt-corpus} reports both the original family counts
and a deterministic four-way regrouping used only for exposition.

\begin{table}[t]
\centering
\footnotesize
\setlength{\tabcolsep}{2pt}
\caption{Composition of the additional 10{,}000-video PT manifest. Family names
and counts are copied from the release audit. The semantic group is a transparent
regrouping by family name, not an additional annotation. ``Total'' counts
records; the manifest contains 3{,}645 unique source-video UIDs.}
\label{tab:pt-corpus}
\begin{tabularx}{\columnwidth}{@{}p{0.22\columnwidth}Xr@{}}
\toprule
Semantic group & Manifest families (records) & Total \\
\midrule
Narration & Narrations (3{,}307) & 3{,}307 \\
Temporal QA & EgoTimeQA (360), QaEgo4D (300), NaQ (210) & 870 \\
Goal--step & GoalStep (106) & 106 \\
Causal/\allowbreak reaction & EgoRe\_long (3{,}027), EgoRe\_cot (2{,}071),
EgoNormia (346), EgoRe\_short (273) & 5{,}717 \\
\midrule
\textbf{Total} & Nine manifest families & \textbf{10{,}000} \\
\bottomrule
\end{tabularx}
\end{table}

\noindent \textbf{Source-disjoint audit.} We canonicalize every EgoReReal source
identifier from Bilibili IDs, upload IDs, formal source hashes, and available
content hashes, and compare this set with each PT record's
source\_video\_uid. No source UID is shared between any manifest family and
EgoReReal. This audit covers all EgoReReal splits, hence no TRAIN, VAL, or TEST
source UID appears in PT.

\noindent \textbf{Inputs, rights, and release boundary.} A PT record stores a
clip reference, its source UID/family, a record-specific prompt, and a target;
the loader accepts video\_uid or path, optional
start/end, prompt, and target. The official
code release references the separately distributed 10k PT adapter, but does not
redistribute the third-party raw videos; access to those videos remains governed
by their source licences.

On EgoReReal, supervised fine-tuning (SFT) uses a two-line plan-and-caption
target: a structured plan (locomotion, direction, turn, posture, duration)
computed from the ground-truth reaction motion and discretized into five fields,
followed by a third-person execution caption. The plan is a training target and
is never supplied at inference. Training minimizes token-level negative
log-likelihood. Inference reads hidden states and generates no text, so the
condition depends on the clip, the fixed instruction, and the target duration
supplied by the protocol. After SFT, the
VLM and its LoRA adapters are frozen while the RoleAdapter and action head are
trained.

\subsection{Prompt and output contract}
\label{sec:supp-method-prompt}

\Cref{tab:supp-prompt} gives the prompt contract. Panel (a) fixes the instruction
used for every clip. It contains no sample-specific answer. At the record level,
PT uses stored, source-specific prompts and targets; (b) is the canonical
causal-reaction template. SFT uses the target grammar in (c); (d) is one
example SFT target.

\begin{table*}[t]
\caption{Prompt contract. (a) Fixed SFT/test-time instruction; (b) canonical PT
template; (c) SFT target grammar; (d) one example SFT target. The instruction
says 1--4\,s; the duration field includes 4.4\,s because the protocol caps
motion at 4.4\,s.}
\label{tab:supp-prompt}
\centering
\begin{minipage}{0.96\textwidth}
{\fontfamily{lmtt}\selectfont\small\raggedright
\textbf{(a) Fixed SFT/test-time instruction}\par\vspace{2pt}
This first-person video ends right before the camera wearer (me) acts next.\\
Predict what I do next in the following 1--4 seconds.\\
First decide the plan, then write the motion caption. Output exactly two lines and nothing else:\\
<plan> locomotion=stay|\allowbreak step|\allowbreak walk|\allowbreak run;\allowbreak
direction=none|\allowbreak forward|\allowbreak forward-right|\allowbreak
right|\allowbreak back-right|\allowbreak back|\allowbreak back-left|\allowbreak
left|\allowbreak forward-left;\allowbreak turn=none|\allowbreak left|\allowbreak
right|\allowbreak around;\allowbreak posture=upright|\allowbreak crouch|\allowbreak jump;\allowbreak
duration=1.5|2.5|3.5|4.4\\
<exec> one third-person caption for a motion generator, starting with ``A person'', at most 30 words, body movements only; be specific about the object, direction, and body part when visible

\vspace{6pt}
\textbf{(b) Canonical PT template}\par\vspace{2pt}
This first-person video ends right before the camera wearer (me) does the next thing.\\
Infer why I act as I do and predict my next action. Output exactly two lines and nothing else:\\
<reason> one or two first-person sentences: my goal or the situation, and why the next action makes sense\\
<next> one sentence describing my next action

\vspace{6pt}
\textbf{(c) SFT target grammar}\par\vspace{2pt}
<plan> locomotion=\char123 locomotion\char125; direction=\char123 direction\char125;
turn=\char123 turn\char125;\\
posture=\char123 posture\char125; duration=\char123 duration\char125\\
<exec> \char123 third-person execution caption\char125

\vspace{6pt}
\textbf{(d) One example SFT target}\par\vspace{2pt}
<plan> locomotion=run; direction=back; turn=around; posture=upright; duration=3.5\\
<exec> A person immediately turns around, grabs the companion's arm with one hand, and runs back while pulling the companion.
}
\end{minipage}
\end{table*}

\Cref{tab:plan-schema} gives the complete vocabulary and the motion-to-plan
rules in the release package. Motion is first canonicalized at 20\,fps. Let $d$ be the
horizontal start-to-end displacement, $p$ the horizontal path length, $v_{95}$
the 95th-percentile horizontal speed, $\theta=\operatorname{atan2}(\Delta
x,-\Delta z)$, and $\psi$ the signed yaw change (positive is left).

\begin{table*}[t]
\centering
\small
\setlength{\tabcolsep}{6pt}
\renewcommand{\arraystretch}{1.05}
\caption{Structured-plan output contract and generation rules. Field order and
separators are fixed as in the target grammar. Inequalities show the implemented
boundary behavior, including equality cases.}
\label{tab:plan-schema}
\begin{tabularx}{\textwidth}{@{}p{0.13\textwidth}p{0.25\textwidth}X@{}}
\toprule
Field & Values & Rule \\
\midrule
\textbf{locomotion} & stay, step, walk, run &
stay iff $d<0.3$\,m and $p<0.6$\,m; otherwise step iff
$d<1.0$\,m; otherwise walk iff $v_{95}<2.2$\,m/s; else run. \\
\textbf{direction} & none, eight 45$^\circ$ sectors & none iff
$d<0.3$\,m; otherwise choose the nearest 45$^\circ$ sector to $\theta$ using
NumPy round-to-even at exact half-sector ties. \\
\textbf{turn} & none, left, right, around &
none iff $|\psi|<30^\circ$; around iff
$|\psi|>135^\circ$; otherwise left for $\psi>0$ and right for $\psi\leq0$. \\
\textbf{posture} & upright, crouch, jump &
crouch iff pelvis drop $>0.25$\,m; else jump iff pelvis
rise $>0.15$\,m; else upright. \\
\textbf{duration} & 1.5, 2.5, 3.5, 4.4\,s & Snap $T/20$ to the nearest listed value; exact ties choose the earlier
value. Thus the intervals are $t\leq2.0$, $2.0<t\leq3.0$,
$3.0<t\leq3.95$, and $t>3.95$\,s. \\
\bottomrule
\end{tabularx}
\end{table*}

\subsection{Hidden-state indexing}
\label{sec:supp-method-indexing}

Each item is prefetched separately, so no batch padding is present. The prefill
sequence is the processor's video block followed by the fixed user instruction,
\textless\textbar im\_end\textbar\textgreater{} and
\textless\textbar im\_start\textbar\textgreater{}assistant; it contains no answer
token. For a layer state $H^{(\ell)}\in\mathbb{R}^{1\times N\times2560}$,
prompt slot $j\in\{0,\ldots,15\}$ is exactly
$H^{(\ell)}[0,N-16+j,:]$. Visual indices are
$I=\{i:\mbox{mm\_token\_type\_ids}[0,i]=2\}$ (the implementation falls back
to nonzero type IDs for processor compatibility). In sequence order, $I$ is
partitioned by torch.chunk into 16 contiguous, near-equal chunks;
visual slot $s$ is the mean of $H^{(\ell)}[0,I_s,:]$. Thus slots index visual
token order, not raw frame number. Both streams are cached in FP16 at layers 9,
18, 27, and 36, with shapes $16\times4\times2560$ (visual) and
$16\times4\times2560$ after transposing the cached prompt tensor. RIV reads
prompt-end layer 36. AEM combines visual layer 27, prompt layer 18, and four
learned instruction-side queries. RIV is read only from the prompt-end stream and
AEM only from the visual and instruction-side streams; neither is computed from
the other. They meet only in the decoder, where RIV enters as the prefix and AEM
as cross-attention memory. Each clip is sampled to 16 frames by the Qwen video
processor; clips shorter than 16 frames use the largest even count. Sampling
spans the clip uniformly and includes the final pre-reaction frame; frames are
resized with a $360\times640$ maximum-pixel budget and no fixed padding.
Architecture sizes are in \cref{sec:supp-exp-protocol}.

\subsection{Independent condition dropout}
\label{sec:supp-method-dropout}

RIV/AEM are dropped independently with probability $p_{\mathrm{d}}=0.1$ and
replaced by a learned null query $\mathbf{r}_0\in\mathbb{R}^{d}$ and a learned
null memory token $\mathbf{e}_0\in\mathbb{R}^{d}$ that fills every memory slot.
Four combinations correspond to the full condition, w/o RIV, w/o AEM, and
w/o both; the both-null combination occurs with probability $0.01$. Nulls are
learned vectors, not zeros, so each combination remains an explicit
condition. Independent dropout keeps the single-branch configurations in the
training distribution; inference always uses the full condition. We also train
a separate CFG arm~\cite{ho2022classifierfreediffusionguidance} with 10\% joint
condition dropout; it is not the main model.

\subsection{Tokenizer and action head}
\label{sec:supp-method-tokenizer}

The residual tokenizer uses $K=6$ quantizers with 512 entries each,
512-dimensional code vectors, and $4\times$ temporal downsampling; each level
quantizes the residual left by the level below. Only the first quantizer is
initialized from a HumanML3D prior~\cite{Guo_2022_CVPR}; the remaining levels
are trained on EgoReReal. We adapt the tokenizer on EgoReReal and freeze it while
training the action head.

The action head contains a masked transformer for the base level and a residual
transformer for the higher levels, following the MoMask masked--residual
design~\cite{Guo_2024_CVPR}. It is conditioned on $(\mathbf{r},\mathbf{e})$
through the prefix and the cross-attention memory. The masked transformer has six layers, six
heads, latent width 384, FFN width 1,024, dropout 0.2, and condition width 512.
It uses bidirectional context rather than autoregressive decoding, so it can
generate variable-length motions. At inference, it starts from $T$
[MASK] tokens, keeps the most probable predictions, and re-masks the
rest; the residual transformer fills the higher levels serially. Training uses
the ground-truth lower-level
codes (teacher forcing) without scheduled sampling; the mask ratio follows a
cosine schedule, and padded positions are excluded from attention and loss. Both
transformers are trained from scratch on EgoReReal, as is the RoleAdapter, which
is separate from the VLM LoRA adapters. Inference uses 18 base and 5 residual
steps with $S=15$ samples and no reranking. A frozen tokenizer decoder
reconstructs the motion from the generated codes. Architecture sizes are in
\cref{sec:supp-exp-protocol}.

\section{Datasheet for EgoReReal}
\label{sec:dataset-datasheet}

EgoReReal contains 2{,}280 real first-\allowbreak person video--\allowbreak text--\allowbreak motion triples from
754 source groups; \Cref{tab:datasheet} summarizes the release.

\begin{table*}[!t]
\centering
\small
\setlength{\tabcolsep}{4pt}
\caption{Datasheet summary for EgoReReal.}
\label{tab:datasheet}
\begin{tabular}{@{}p{0.14\textwidth}p{0.82\textwidth}@{}}
\toprule
Motivation & Egocentric reaction motion generation: predict a plausible whole-body
reaction that the wearer could perform immediately after a first-person clip. \\
Composition & 2{,}280 video--\allowbreak text--\allowbreak motion triples from 754 source groups, split
1{,}854/213/213; five scenario categories (A/B/C/D/E);
2{,}280 live PICO captures of reenacted reactions; 2{,}280 Chinese reaction annotations, each with a
reviewed English translation, an exec caption, and a structured plan. \\
Collection & Public first-person videos (Ego4D, Bilibili, YouTube) and annotator-uploaded
batches; Qwen3-VL~\cite{bai2025qwen3vltechnicalreport} screening retained 2{,}310 of
3{,}449 candidates; clip cutting before the reaction; five independent
reviewers; PICO 4 Ultra capture of reenacted reactions by five trained performers,
with three PICO Motion Trackers (waist and both feet); GMR~\cite{11697263} retargeting. \\
Preprocessing & GMR retargeting to 29 DoF, then 22-joint SMPL-22~\cite{SMPL:2015}
and 263-dimensional HumanML3D~\cite{Guo_2022_CVPR} features at 20\,fps; bone lengths
preserved; first-frame canonicalization (root at origin, floor at zero, forward $-z$). \\
Uses & Training and evaluation of video-conditioned reaction motion generation; the
text is an auxiliary condition and a reference, not a test-time input. \\
Distribution & Links and timestamps only; no source-video or clip redistribution.
Annotations and motions are research-only; source-platform licenses apply;
takedown and opt-out requests are honored. \\
Consent & All mocap performers, annotators, and raters gave explicit informed
consent to the release of derived motion and annotations. We did not
independently obtain consent from source-video participants; their footage
remains under the original platform/source terms and is not redistributed. \\
Ethics & Example frames are face- and subtitle-blurred. \\
Maintenance & Versioned release with FROZEN.json, SHA256 checksums of every
file, and per-record provenance (PICO/GMR/clip hashes). \\
\bottomrule
\end{tabular}
\end{table*}

The split used in all experiments is given in \cref{tab:supp-split}.

\begin{table}[!htbp]
\centering
\small
\setlength{\tabcolsep}{3.5pt}
\caption{EgoReReal split used in all experiments. A source group collects clips
sharing an original video link or the same Ego4D segment; each group appears in
exactly one split. Category counts are A/B/C/D/E.}
\label{tab:supp-split}
\begin{tabular*}{\columnwidth}{@{\extracolsep{\fill}}lrrrrrrr@{}}
\toprule
Split & Clips & Groups & A & B & C & D & E \\
\midrule
Train & 1{,}854 & 603 & 189 & 554 & 238 & 612 & 261 \\
Val   & 213 & 74 & 22 & 64 & 27 & 70 & 30 \\
Test  & 213 & 77 & 22 & 64 & 27 & 70 & 30 \\
\midrule
Total & 2{,}280 & 754 & 233 & 682 & 292 & 752 & 321 \\
\bottomrule
\end{tabular*}
\end{table}

Curation proceeds from 3{,}449 candidate videos to 2{,}310 after Qwen3-VL
screening and 2{,}280 motion-backed triples in the final release. Five
annotators produced the Chinese descriptions, trimming each video to end
immediately before reaction onset and writing from pre-reaction frames only;
five reviewers checked trigger visibility, timing consistency, and use of only
pre-reaction information. In the final capture round, 759 of 1,479 reviewed
motion records (51.3\%) were accepted. Five trained performers watched each clip, read
its description, and reenacted the response. Motion was retargeted from the 24-joint capture to
29 DoF with GMR and converted to 22-joint SMPL-22/HumanML3D at 20\,fps; no
motion was taken from a public library or synthesized. All 2{,}280 triples have
motion and text.

\noindent \textbf{Release contents.} The release package contains the split files,
per-clip reaction text, English translation, exec caption, structured plan,
263-dimensional motion features, and provenance hashes. Source videos are not
redistributed; each record points to the source platform or to the Ego4D
identifier. Code, configuration files, and evaluation scripts will be released
separately.

\noindent \textbf{Capture device.} The rig is a PICO 4 Ultra headset with three
PICO Motion Trackers worn at the waist and on both feet. PICO's Body Tracking
SDK fuses headset, controller, and tracker poses into a 24-joint full-body
skeleton. These joints are estimates, not 24 measured markers: the three
trackers anchor the pelvis and feet, and the remaining joints follow from the
headset and controller poses together with the tracker configuration. The
body-tracking stream is recorded at approximately 90\,Hz (median frame interval
11.1\,ms in the recorded stream) and resampled to 20\,fps after retargeting.
The 90\,Hz figure refers to the recorded stream, not to the headset display
refresh rate. Captured reactions average 51.8 frames (2.59\,s) and total
1.64\,h; pre-reaction clips range 0.3--14.9\,s, average 3.19\,s (median
2.52\,s), and 96.3\% are under 8\,s.

\subsection{Comparison with related datasets}
\label{sec:supp-dataset-comparison}

\Cref{tab:dataset-comparison} compares EgoReReal with related datasets.

\begin{table*}[!t]
\centering
\small
\setlength{\tabcolsep}{5pt}
\caption{Comparison with related datasets. Scale is reported as in the original papers.
ViMo mixes public, rendered, and generated videos and obtains motions from libraries or
generators; HumanML3D is a text--motion dataset without first-person video. EgoReReal
provides real first-person video, live-captured reenacted motion, and per-clip reaction
text.}
\label{tab:dataset-comparison}
\begin{tabular*}{\textwidth}{@{\extracolsep{\fill}}l l r c c c@{}}
\toprule
Dataset & Modality & Scale & Real ego video & Live mocap & Per-clip text \\
\midrule
Ego4D~\cite{Grauman_2022_CVPR}       & ego video            & 3{,}670\,h          & Yes   & No    & No \\
Ego-Exo4D~\cite{Grauman_2024_CVPR}           & ego+exo video        & 1{,}286\,h          & Yes   & No    & No \\
EgoSchema~\cite{NEURIPS2023_90ce332a}          & ego video QA         & 5{,}063 videos      & Yes   & No    & QA (not reaction) \\
HumanML3D~\cite{Guo_2022_CVPR}  & text+motion          & 14{,}616 motions    & No    & Yes   & Yes \\
ViMo~\cite{Yu_2025_ICCV}              & video+motion         & 3{,}500 pairs       & Mixed & No    & No \\
\textbf{EgoReReal (ours)}           & ego video+text+motion & 2{,}280 triples & \textbf{Yes} & \textbf{Yes} & \textbf{Yes} \\
\bottomrule
\end{tabular*}
\end{table*}

\subsection{Category definitions}
\label{sec:category-defs}

\begin{figure*}[!t]
\centering
\includegraphics[width=\linewidth]{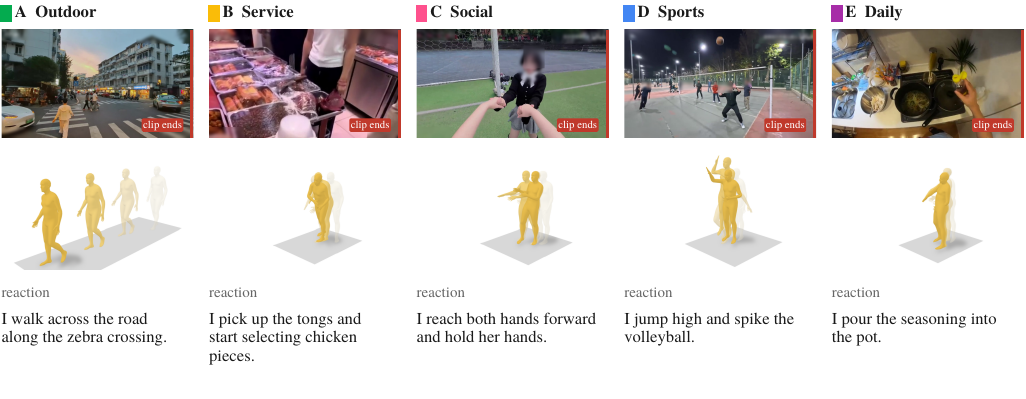}
\caption{One example per category. Each column: last pre-reaction frame (red bar:
clip end), GT reaction (time-colored trail), and the reaction text. Motion is a
PICO reenactment capture retargeted to 22 joints; categories A/B/C/D/E.}
\label{fig:supp-dataset-examples}
\end{figure*}

Categories follow what the wearer is doing and in what role; search keywords and
titles are not used. We apply the criteria in order: work task, social
interaction, sport, outdoor navigation, then indoor daily life. Ambiguous clips
are left unlabeled instead of forced into a category. \Cref{tab:categories}
lists the criteria, and \cref{fig:supp-dataset-examples} gives one example per
category.

\begin{table}[!t]
\centering
\small
\setlength{\tabcolsep}{3pt}
\caption{Category definitions used for EgoReReal. Criteria are applied in order;
examples are non-exhaustive.}
\label{tab:categories}
\begin{tabularx}{\columnwidth}{@{}c l X@{}}
\toprule
Code & Name & Criterion \\
\midrule
A & Outdoor navigation & Walking, hiking, crossing streets, commuting or travel cycling,
boating, etc. \\
B & Service work & The wearer is a worker completing a task for a customer or employer:
kitchen, restaurant, delivery, cashier, stocking, repair, construction, stall, shop, etc. \\
C & Social interaction & Interaction between people is the core of the clip: dates,
friends/family gatherings, face-to-face conversation, handing objects, helping others, etc. \\
D & Sports & The wearer participates in exercise, training, or competition: ball games,
fitness, running, swimming, skiing, climbing, boxing, training cycling, etc. \\
E & Daily life & The wearer is at home doing ordinary indoor tasks: cooking, eating,
cleaning, laundry, organizing, personal care, pet care, dorm life, etc. \\
\bottomrule
\end{tabularx}
\end{table}

\subsection{Licensing, privacy, and limitations}
\label{sec:dataset-ethics-suppl}

\noindent \textbf{Data rights and licensing.} We do not redistribute source
videos or derived clips. Each triple in the release package provides a source-video link (or
the Ego4D identifier), clip start/end timestamps, reaction text, structured
plan, and motion. Source videos remain under their original terms: Ego4D under
its license, Bilibili and YouTube under the platform terms, and
annotator-uploaded videos with the uploader's permission. Annotations and
motions will be released under a research-only license for non-commercial use.
Users must comply with the source-platform terms, must not attempt
re-identification, and must not use the data for surveillance or commercial
deployment.

\noindent \textbf{Consent and privacy.} No IRB review was carried out for this
study. The study involved human participants only in motion-capture reenactment
and subjective rating. These components were minimal-risk behavioral research
involving adult volunteers who gave explicit informed consent. Participation was
voluntary, no deception was used, no vulnerable populations were involved, and
no health, genetic, or other sensitive private information was collected. Source
videos are either public or provided by uploaders with permission and are not
redistributed; all released motion and annotations are de-identified. All
participants provided informed consent as described below.

All mocap performers, annotators, and
raters participated voluntarily and gave explicit informed consent to the
release of derived motion and annotations. Source-video participants are not
independently consented by us: their footage remains under the original platform
or source dataset terms, we do not redistribute it, and we do not claim
independent consent from bystanders. These are distinct consent bases. We do not attempt
re-identification; example frames in the paper are face- and subtitle-blurred,
and the release contains no identifiable footage. The release does not include
participant demographics or contact information.

\noindent \textbf{Takedown and opt-out.} We honor takedown and opt-out requests
from source platforms, uploaders, or depicted individuals. Upon a valid request
we remove the corresponding link and annotation and update the release. If a
source link becomes unavailable, the record keeps its provenance metadata but is
marked unavailable.

\noindent \textbf{Provenance and integrity.} Each record keeps its title,
source\_id, its source URL or dataset homepage where available, and
source-video and clip checksums where available. Splits are assigned by source
label, and duplicate and source checks use these checksums. Where platform terms
prohibit a direct link, we provide the source dataset identifier. Performer
identity is not tied to a source group. Since each target is a single reaction,
motion is capped at 88 frames (4.4\,s) from the start of processing; capture is
timed so the reaction completes inside this window.

\noindent \textbf{Intended use and potential impact.} EgoReReal is intended for
research on embodied perception and reaction motion generation. It should not be
used for surveillance, re-identification, or commercial deployment. We do not
claim demographic or geographic balance, and the motion is reenacted by five
performers, not recorded from the original wearers; these choices limit
population-level generalization. Users should evaluate models across scenarios
and participant groups before deployment. The dataset contains short, everyday
first-person clips and is not a safety-certified benchmark for real-world
control.


\section{Supplementary experiments}
\label{sec:supp-exp}

\subsection{Evaluation protocol}
\label{sec:supp-exp-protocol-brief}

R and FID use one text--motion evaluator, initialized from the official
HumanML3D text\_mot\_match model~\cite{Guo_2022_CVPR} and adapted
on the 1,854 TRAIN clips of the source-disjoint (unseen-source) split.
Statistics use TRAIN only;
three evaluator seeds are trained, and the checkpoint is selected on the 213 VAL
clips by text-to-motion R@3. TEST is used neither for training nor selection.
The captured reference is reported in Table~\ref{tab:supp-main-gt}.
Architecture and inference settings are in \cref{sec:supp-exp-protocol}.

\noindent \textbf{Retrieval and FID aggregation.} For each of the 15 samples,
every clip is scored in 20 pools containing one positive and 31 source-excluded
negatives; all methods share the pools and the RNG seed. R@K is the fraction of
pools in which the positive's rank is at most K, averaged over samples and clips. FID
is computed separately for each sample index (generated vs.\ GT embeddings after
cropping to the shorter length) and averaged over the 15 indexes. No sample is
selected by an oracle or by GT at test time.

\noindent \textbf{Significance of the main comparison.}
\Cref{tab:supp-significance} reports a source-clustered paired bootstrap
(10{,}000 resamples over the 77 TEST source groups) for R@1 and R@3.
RIVEN has higher R@1/R@3 than HERO~\cite{Yu_2025_ICCV}; the main-table R@1
margin is $+4.6$ points (difference of means), and the source-clustered
bootstrap gives $+4.4$ (95\% CI $1.3$--$7.6$, $p=0.004$). R@3 is $+8.1$
(95\% CI $3.4$--$12.7$, $p=0.0002$).
Against NOUS~\cite{zhou2026nousvideodriven3dhuman} the R@1/R@3 differences are
not significant (R@1 $+1.5$, $p=0.486$; R@3 $+1.0$, $p=0.757$). These margins
do not support a ranking claim over NOUS. Bootstrap deltas use pooled
per-clip hits; the main text quotes $+4.6$ from the mean difference. We did not
compute a source-clustered FID bootstrap; the main table reports its seed SD.

\begin{table}[t]
\centering
\small
\setlength{\tabcolsep}{3pt}
\caption{Source-clustered paired bootstrap for R@1 and R@3 on TEST (3 model
seeds $\times$ 3 evaluator seeds, 77 source clusters, 10{,}000 resamples).
$\Delta$ is RIVEN minus the baseline in percentage points; 95\% CI in brackets.
Positive is better.}
\label{tab:supp-significance}
\begin{tabular*}{\columnwidth}{@{\extracolsep{\fill}}llrll@{}}
\toprule
Baseline & Metric & $\Delta$ (pp) & 95\% CI & $p$ \\
\midrule
HERO & R@1 & $+4.4$ & $[1.3,\,7.6]$ & $0.004$ \\
     & R@3 & $+8.1$ & $[3.4,\,12.7]$ & $0.0002$ \\
\midrule
NOUS & R@1 & $+1.5$ & $[-2.6,\,5.5]$ & $0.486$ \\
     & R@3 & $+1.0$ & $[-5.5,\,7.0]$ & $0.757$ \\
\bottomrule
\end{tabular*}
\end{table}

\subsection{Training and compute record}
\label{sec:supp-exp-training}

\Cref{tab:training-record} consolidates the training scripts and recorded
configurations in the release package.

\begin{table*}[!t]
\centering
\footnotesize
\setlength{\tabcolsep}{3pt}
\caption{End-to-end training record. Batch is the effective batch per optimizer
update. WD is weight decay; clip is the global gradient-norm cap. A dash means
none. Selection uses VAL only.}
\label{tab:training-record}
\begin{tabularx}{\textwidth}{@{}p{0.12\textwidth}p{0.20\textwidth}p{0.21\textwidth}p{0.23\textwidth}X@{}}
\toprule
Stage & Budget / batch & Optimizer / LR / WD & Schedule / warmup / clip & Precision, seed, selection \\
\midrule
VLM PT & 1 epoch; 1{,}250 updates; batch 8 (micro-batch 1, accumulation 8) & AdamW; $10^{-4}$; WD 0 & Cosine; 3\% linear warmup; clip 1.0 & BF16 backbone; epoch 1 adapter \\
VLM SFT & 3 epochs; about 696 updates; batch 8 (micro-batch 1, accumulation 8) & AdamW; $10^{-4}$; WD 0 & Cosine; 3\% linear warmup; clip 1.0 & BF16 backbone; seed 20261101; lowest VAL token NLL, epoch 2 \\
Residual tokenizer & 3{,}000 updates; batch 64; random windows of 16--208 frames & AdamW $(\beta=.9,.99)$; $2\!\times\!10^{-4}$; WD $10^{-4}$ & Multi-step at 2{,}100/2{,}700, factor 0.5; no warmup; no clipping & FP32; seeds 20261101--03; lowest VAL reconstruction MPJPE \\
RoleAdapter/\allowbreak head & 11{,}500 updates (about 200 epochs); batch 32 & AdamW $(\beta=.9,.99)$; $10^{-4}$; WD $10^{-5}$ & 200-step linear warmup; $\times0.1$ after step 8{,}050; clip 1.0 & FP32; seeds 20261101--03; VAL R@3, selected steps 9{,}000/10{,}500/9{,}000 \\
Evaluator & 300 epochs / 17{,}100 updates; batch 32 & Adam; $10^{-4}$; WD 0 & No scheduler or warmup; clip 0.5 & FP32; seeds 20261111--13; best VAL R@3, evaluated every 10 epochs \\
\bottomrule
\end{tabularx}
\end{table*}

\noindent \textbf{Tokenizer windows.} The tokenizer is trained on the uncapped
full motion sequences. Random windows are clipped to each sequence's length,
and any batch padding is excluded from attention and loss. The 88-frame cap
applies to action-head training, not to tokenizer adaptation.

\noindent \textbf{Seeds and compute.} Model seeds are 20261101, 20261102, and
20261103. Evaluator seeds are 20261111, 20261112, and 20261113; the
source-disjoint split seed is 20261112. Training used eight
NVIDIA A100-SXM4 GPUs with 80\,GB each. SFT, tokenizer, action-head, and evaluator
scripts use one selected GPU per run; PT supports distributed execution. SFT
took 5{,}875\,s (1.63\,h) and 9.8\,GiB peak allocated memory on one
A100. At inference, the Qwen backbone runs in BF16, cached prompt/visual features
are FP16, and RoleAdapter, action head, and motion generator run in FP32.

\noindent \textbf{Parameterization.} The Qwen3-VL-4B-Instruct backbone has
4{,}437{,}815{,}808 parameters. In every one of its
36 language-model layers, rank-16 LoRA is inserted into
q/k/v/o\_proj and gate/up/down\_proj: 252 adapted linear
modules in total, with $\alpha=32$ and dropout 0.05. We freeze the vision tower.
Adapters contain 33{,}030{,}144 trainable parameters; the adapted VLM has
4{,}470{,}845{,}952 total parameters, of which 0.739\% are trainable. PT and SFT
update only these adapters. RoleAdapter/action-head dimensions are given in
\cref{sec:supp-exp-protocol}.

\noindent \textbf{Baselines.} All motion heads, including baselines and
ablations, are trained for 200 epochs. Baseline heads use their native
architectures and checkpoint rules.

\Cref{tab:supp-stage-data} lists the data partition and selection rule for each
stage. Only TRAIN is used for parameter updates; VAL is used for selection, and
TEST is used once after all stages are frozen.

\begin{table}[t]
\centering
\footnotesize
\setlength{\tabcolsep}{3pt}
\caption{Data partition and selection for each stage. TEST is not used for
training or selection.}
\label{tab:supp-stage-data}
\begin{tabular*}{\columnwidth}{@{\extracolsep{\fill}}p{0.27\columnwidth}p{0.39\columnwidth}p{0.28\columnwidth}@{}}
\toprule
Stage & Data & Selection \\
\midrule
VLM PT & 10k external clips (source-disjoint) & epoch 1 \\
VLM SFT & EgoReReal TRAIN (TEST sealed) & VAL token NLL (ep.\ 2) \\
RVQ tokenizer & TRAIN & VAL recon.\ MPJPE \\
RoleAdapter/\allowbreak head & TRAIN & VAL R@3 \\
Evaluator & TRAIN & VAL R@3 \\
TEST & once, after freeze & --- \\
\bottomrule
\end{tabular*}
\end{table}

\subsection{Core ablations}
\label{sec:supp-exp-core}

\begin{figure}[t]
\centering
\includegraphics[width=\columnwidth]{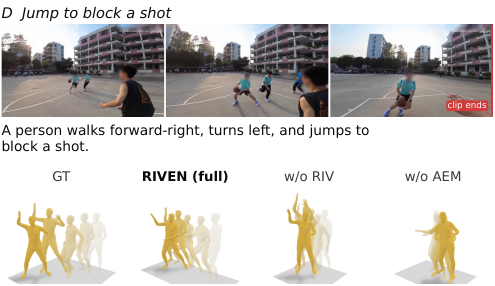}
\caption{Qualitative ablation on a held-out clip (D, jumping to block a shot).
Top: frames before the reaction; the clip ends at the red mark. Bottom: GT, the
full model, and the two single-branch variants; trails are time-colored. Faces
and subtitles are masked.}
\label{fig:supp-ablation-qual}
\end{figure}

\noindent \textbf{RIV/AEM ablation.} The full RIV/AEM ablation is in Table~3 of
the main paper; \cref{fig:supp-ablation-qual} shows single-branch qualitative
examples.

\noindent \textbf{Conditioning-interface controls.} \Cref{tab:supp-attr} varies
only the interface while holding the Qwen features, VQ, generator, budget,
seeds, and checkpoint selection fixed. In the interface block, the full RIV/AEM
condition gives the best FID and R@2/R@3; a global prefix alone, token memory
alone, and a flat shared adapter all fall short. Retrained single-channel
rows are in the main paper's Table 3. Replacing the Qwen condition with HERO's
TC-CLIP encoder raises FID to 3.32 while retrieval stays comparable; across the
three seeds, Qwen lowers FID by 0.80. Reassigning the readout layers changes FID
by up to about 0.9 and R@2 by about one point. Linear probes recover locomotion
and direction most accurately from AEM instruction-side tokens, followed by RIV and TC-CLIP
features; category accuracy reaches 83.6\% from AEM visual tokens and 79.8\% from
RIV.

\begin{table}[t]
\centering
\footnotesize
\setlength{\tabcolsep}{2pt}
\caption{Conditioning-interface controls on the unseen-source split (TEST,
200 epochs, three model seeds, VAL-selected checkpoints, $S=15$, three
evaluator seeds). All rows share the Qwen features, VQ, generator, and budget,
except the TC-CLIP row, which replaces the condition source. Prefix only uses
the global prefix without AEM. Memory only uses token memory without RIV. Flat
adapter is a single shared adapter. Top block: interface controls; bottom:
condition-source control. Structural swaps are isolated in
\cref{tab:supp-structural}.}
\label{tab:supp-attr}
\begin{adjustbox}{max width=\linewidth}
\begin{tabular}{@{}lrrrr@{}}
\toprule
Interface & FID$\downarrow$ & R@1$\uparrow$ & R@2$\uparrow$ & R@3$\uparrow$ \\
\midrule
RIV/AEM & 2.52\,$\pm$\,0.61 & \textbf{0.198}\,$\pm$\,0.008 & \textbf{0.325}\,$\pm$\,0.007 & \textbf{0.419}\,$\pm$\,0.006 \\
Prefix only & 3.48\,$\pm$\,0.82 & 0.181\,$\pm$\,0.008 & 0.302\,$\pm$\,0.012 & 0.396\,$\pm$\,0.015 \\
Memory only & 4.28\,$\pm$\,1.86 & 0.189\,$\pm$\,0.007 & 0.304\,$\pm$\,0.003 & 0.391\,$\pm$\,0.002 \\
Flat adapter & 4.39\,$\pm$\,1.00 & 0.190\,$\pm$\,0.002 & 0.307\,$\pm$\,0.002 & 0.395\,$\pm$\,0.007 \\
\midrule
TC-CLIP & 3.32\,$\pm$\,0.56 & 0.195\,$\pm$\,0.015 & 0.321\,$\pm$\,0.022 & 0.418\,$\pm$\,0.026 \\
\bottomrule
\end{tabular}
\end{adjustbox}

\end{table}

\noindent \textbf{Diversity.} The FID gain does not come from a collapsed
distribution. On TEST, RIVEN's Diversity is 18.28, close to the captured
reference (18.92) and above HERO (16.41); NOUS is 19.00. RIVEN is therefore
second in diversity and first in FID among the compared methods.

\noindent \textbf{Reconstruction floors.} \Cref{tab:supp-floors} encodes and
decodes GT TEST motion with each method's own tokenizer, without condition,
action head, or sampling. Floors are 0.24--1.18 for the mask-diffusion/residual
family, far below the corresponding generated FID. RIVEN's floor (1.18) is higher
than HERO/NOUS's (0.24), yet its reconstruction MPJPE (0.480) is the lowest in
that family, so tokenizer reconstruction alone does not account for the FID gap. After
3,000 VQ adaptation steps, T2M-GPT's floor (21.39) is close to its generated FID
(21.60), leaving a small and uninformative FID$-$floor of 0.21.

\begin{table*}[t]
\centering
\small
\setlength{\tabcolsep}{8pt}
\caption{Tokenizer reconstruction floors on the unseen-source split. GT TEST
motion is encoded and decoded by each method's own tokenizer, with no condition,
action head, or sampling, and measured under the same evaluator. Recon MPJPE is
in meters, computed over all 22 joints after yaw-aligning the first frame
(initial hip axis) and matching the initial root to GT. FID$-$floor is a
descriptive gap, not a standardized decomposition, and does not strictly isolate
the tokenizer contribution. T2M-GPT's VQ was adapted for 3,000 iterations; its
floor is close to its generated FID, so its FID$-$floor is small and not
informative.}
\label{tab:supp-floors}
\begin{tabular*}{\linewidth}{@{\extracolsep{\fill}}lrrrr}
\toprule
Method & FID floor & Recon MPJPE (m) & Main FID & FID$-$floor \\
\midrule
RIVEN & 1.18\,$\pm$\,0.13 & \textbf{0.480} & 2.52 & 1.34 \\
HERO & \textbf{0.24}\,$\pm$\,0.03 & 0.506 & 9.17 & 8.93 \\
NOUS & \textbf{0.24}\,$\pm$\,0.03 & 0.506 & 6.48 & 6.24 \\
MoMask & 0.54\,$\pm$\,0.12 & 0.498 & 36.64 & 36.10 \\
BAMM & 0.39\,$\pm$\,0.04 & 0.509 & 14.97 & 14.58 \\
T2M-GPT & 21.39\,$\pm$\,2.85 & 0.214 & 21.60 & 0.21 \\
MLD & 27.70\,$\pm$\,3.63 & 0.565 & 73.06 & 45.36 \\
\bottomrule
\end{tabular*}

\end{table*}

\noindent \textbf{Per-category R@2.} \Cref{tab:supp-category} splits R@2 by
category. RIVEN leads on outdoor navigation (0.340 vs 0.228 for HERO and 0.221
for NOUS), service work (0.250 vs 0.192 and 0.202), and daily life (0.490 vs
0.329 and 0.455). NOUS leads on sports (0.450 vs 0.371 for RIVEN; HERO 0.313).
On social interaction, RIVEN reaches 0.185 and HERO 0.197, while T2M-GPT~\cite{Zhang_2023_CVPR} is
highest (0.244). Each subset contains 22--70 clips, so these gaps are
descriptive.

\noindent \textbf{Failure modes.} The two categories where RIVEN is not strongest
isolate the remaining weakness. Social interaction (C) needs hand--object and
person--person detail that a global prefix may under-specify; sports (D)
combines fast body dynamics with short motions. These are descriptive gaps on
22--70 clips, not tuned per category.

\noindent \textbf{Human evaluation protocol.} Fifty held-out TEST clips were
stratified by category. Each case showed the pre-reaction video and four motions
(GT, RIVEN, NOUS, HERO) with method identities hidden; ten raters scored
situational plausibility and motion realism on 5-point scales. Comparisons use a
source-clustered paired bootstrap; the main text reports the scores.

\begin{table*}[t]
\centering
\small
\setlength{\tabcolsep}{4pt}
\caption{R@2 by scenario category on the unseen-source split (TEST,
mean$\pm$SD over three model seeds, each averaging three evaluator seeds).
A/B/C/D/E are the five categories. NOUS uses its official reaction-category
prototype loss; RIVEN, HERO, and the text methods do not.}
\label{tab:supp-category}
\begin{tabular*}{\textwidth}{@{\extracolsep{\fill}}lrrrrr@{}}
\toprule
Method & A & B & C & D & E \\
\midrule
MDM & 0.123\,$\pm$\,0.022 & 0.123\,$\pm$\,0.016 & 0.101\,$\pm$\,0.024 & 0.188\,$\pm$\,0.035 & 0.192\,$\pm$\,0.047 \\
MLD & 0.054\,$\pm$\,0.005 & 0.067\,$\pm$\,0.010 & 0.067\,$\pm$\,0.005 & 0.090\,$\pm$\,0.012 & 0.076\,$\pm$\,0.010 \\
T2M-GPT & 0.214\,$\pm$\,0.095 & 0.139\,$\pm$\,0.018 & \textbf{0.244}\,$\pm$\,0.059 & 0.282\,$\pm$\,0.021 & 0.288\,$\pm$\,0.041 \\
BAMM & 0.074\,$\pm$\,0.008 & 0.075\,$\pm$\,0.003 & 0.085\,$\pm$\,0.005 & 0.102\,$\pm$\,0.009 & 0.084\,$\pm$\,0.006 \\
MoMask & 0.078\,$\pm$\,0.020 & 0.094\,$\pm$\,0.018 & 0.072\,$\pm$\,0.028 & 0.113\,$\pm$\,0.014 & 0.093\,$\pm$\,0.015 \\
HERO & 0.228\,$\pm$\,0.047 & 0.192\,$\pm$\,0.037 & 0.197\,$\pm$\,0.073 & 0.313\,$\pm$\,0.068 & 0.329\,$\pm$\,0.094 \\
NOUS & 0.221\,$\pm$\,0.063 & 0.202\,$\pm$\,0.009 & 0.104\,$\pm$\,0.044 & \textbf{0.450}\,$\pm$\,0.017 & 0.455\,$\pm$\,0.085 \\
RIVEN & \textbf{0.340}\,$\pm$\,0.024 & \textbf{0.250}\,$\pm$\,0.015 & 0.185\,$\pm$\,0.042 & 0.371\,$\pm$\,0.013 & \textbf{0.490}\,$\pm$\,0.019 \\
\bottomrule
\end{tabular*}

\end{table*}

\subsection{Controls and robustness}
\label{sec:supp-exp-controls}

\noindent \textbf{Readout choices.} The one-factor sweep over layers, pooling,
instruction-side queries, and visual-token count is in the main paper. No alternative
improves both FID and retrieval, so we keep the final/intermediate/lower
configuration.

\noindent \textbf{Tokenizer initialization.} \Cref{tab:supp-vq-init} compares
the HumanML3D-initialized RVQ with random initialization under the same tokenizer
training and head. The prior gives FID 2.52 and R@2 0.325; random initialization
gives 2.99 and 0.321. Paired differences fall within seed noise (FID
$+0.47\pm0.62$), so the prior aids optimization but does not change the final
result.

\begin{table}[t]
\centering
\caption{Tokenizer initialization on the unseen-source split (TEST, 200 epochs,
three model seeds). Both arms use the same tokenizer training and motion head,
so the comparison isolates initialization.}
\label{tab:supp-vq-init}
\footnotesize
\setlength{\tabcolsep}{1pt}
\begin{adjustbox}{max width=\linewidth}
\begin{tabular}{@{}lrrrr@{}}
\toprule
Tokenizer init & FID$\downarrow$ & R@1$\uparrow$ & R@2$\uparrow$ & R@3$\uparrow$ \\
\midrule
HumanML3D & 2.52\,$\pm$\,0.61 & 0.198\,$\pm$\,0.008 & 0.325\,$\pm$\,0.007 & 0.419\,$\pm$\,0.006 \\
Random init & 2.99\,$\pm$\,0.39 & 0.192\,$\pm$\,0.014 & 0.321\,$\pm$\,0.012 & 0.418\,$\pm$\,0.010 \\
\bottomrule
\end{tabular}
\end{adjustbox}

\end{table}

\noindent \textbf{Adaptation stages.} \Cref{tab:supp-pt-sft} fixes the
RoleAdapter and head while changing only the VLM condition: base Qwen,
egocentric pretraining only, reaction SFT only, and both. FID is 2.65, 4.01,
2.61, and 2.52, with R@2 0.330, 0.320, 0.316, and 0.325. No arm separates reliably,
and base Qwen is already a strong video condition. Base Qwen's R@2
(0.330) is slightly above PT+SFT (0.325), so retrieval is not attributable to PT
or SFT; the interface is the main contribution. PT+SFT and SFT-only are nearly
identical (cosine 0.984 at the prompt-end readout, 0.991 for visual memory), so SFT
erases the effect of pretraining initialization. Adaptation is a training
configuration, not a measured source of gain.

\begin{table}[t]
\centering
\caption{Adaptation stages on the unseen-source split (TEST, 200 epochs, three
model seeds). The RoleAdapter and the motion head are fixed; only the VLM
condition changes. FID and R are mean$\pm$SD, each model seed averaging three
evaluator seeds.}
\label{tab:supp-pt-sft}
\footnotesize
\setlength{\tabcolsep}{2pt}
\begin{adjustbox}{max width=\linewidth}
\begin{tabular}{@{}lrrrr@{}}
\toprule
Condition & FID$\downarrow$ & R@1$\uparrow$ & R@2$\uparrow$ & R@3$\uparrow$ \\
\midrule
Base Qwen & 2.65\,$\pm$\,0.92 & 0.202\,$\pm$\,0.003 & 0.330\,$\pm$\,0.005 & 0.424\,$\pm$\,0.011 \\
+ PT only & 4.01\,$\pm$\,2.12 & 0.199\,$\pm$\,0.009 & 0.320\,$\pm$\,0.013 & 0.409\,$\pm$\,0.014 \\
+ SFT only & 2.61\,$\pm$\,0.69 & 0.190\,$\pm$\,0.013 & 0.316\,$\pm$\,0.012 & 0.412\,$\pm$\,0.012 \\
+ PT + SFT & 2.52\,$\pm$\,0.61 & 0.198\,$\pm$\,0.008 & 0.325\,$\pm$\,0.007 & 0.419\,$\pm$\,0.006 \\
\bottomrule
\end{tabular}
\end{adjustbox}

\end{table}

\noindent \textbf{Guidance-scale control.} We also swept guidance scales
1.0--3.0 in a separate arm with 10\% joint condition dropout and a matched null
branch ($\mathbf{g}=0$, memory $=0$). FID rises monotonically from 3.09 to 7.54
while R@1/R@2/R@3 do not improve, so the main model uses scale 1. Because the arm
uses different dropout, its absolute values are not comparable to the main
model.

\noindent \textbf{Capacity and tokenizer controls.} \Cref{tab:supp-structural}
compares the full model with alternative access structures and a shared
HERO/NOUS tokenizer. Unlike the one-factor readout sweep in the main paper, this
table changes the access topology or tokenizer. A
single-tower adapter is worse (FID 3.29). To examine whether the performance
advantage originates from motion tokenization, we replace RIVEN's tokenizer with
the RVQ shared by HERO and NOUS while retaining the RIVEN conditioning interface.
Under this shared tokenizer, RIVEN achieves FID 2.08, compared with 6.48 for
NOUS. A shared-tokenizer variant also obtains better numerical results than the
default RIVEN configuration (FID 2.52), indicating that tokenizer choice affects
absolute performance. We fixed the main tokenizer before this control was run,
so the 2.08 row is a post-freeze control, not a selection candidate. We
keep the default tokenizer because it is matched to EgoReReal; the
shared-tokenizer row exists to hold tokenization fixed against NOUS. RIVEN
retains its advantage over NOUS when tokenization is held fixed,
supporting the contribution of the conditioning interface. All controls keep the
generator and budget fixed; the paper uses the full interface, and every row
here is selected on VAL R@3.

\begin{table}[t]
\centering
\footnotesize
\setlength{\tabcolsep}{3pt}
\caption{Structural-access and tokenizer controls on the unseen-source split
(TEST, 200 epochs, three model seeds, R@3-selected checkpoints). Rows change
the access topology or tokenizer, not a single readout hyperparameter;
the full row is included only as an anchor. Values are FID mean$\pm$SD and R
means over model seeds.}
\label{tab:supp-structural}
\begin{adjustbox}{max width=\linewidth}
\begin{tabular}{@{}lrrrr@{}}
\toprule
Variant & FID$\downarrow$ & R@1$\uparrow$ & R@2$\uparrow$ & R@3$\uparrow$ \\
\midrule
FULL & 2.52\,$\pm$\,0.61 & 0.198 & 0.325 & 0.419 \\
Inverse prefix/memory swap & 2.99\,$\pm$\,0.30 & 0.190 & 0.309 & 0.401 \\
Prefix/memory source swap & 2.67\,$\pm$\,0.45 & 0.200 & 0.324 & 0.418 \\
Equal-capacity single tower & 3.29\,$\pm$\,0.44 & 0.190 & 0.317 & 0.413 \\
RIVEN + HERO/NOUS RVQ & \textbf{2.08}\,$\pm$\,0.42 & 0.203 & 0.333 & 0.430 \\
\bottomrule
\end{tabular}
\end{adjustbox}
\end{table}

\noindent \textbf{Plan probe.} Probes are linear classifiers fit on the 1{,}854
TRAIN features and evaluated on the 213 VAL clips; the macro score is the mean
accuracy over the five plan fields. The plan probe reaches macro 0.610
(locomotion 0.52, direction 0.54, duration 0.43, turn 0.67, posture 0.89).
For the 5-way category probe, AEM visual reaches 83.6\% and RIV 79.8\%, against
a 33.0\% majority and 23.5\% random baseline. Majority baselines for the five
plan fields are 36.6\% (locomotion), 41.1\% (direction), 72.0\% (turn), 89.7\%
(posture), and 35.9\% (duration). Locomotion and direction show the largest
gains over majority; turn and posture are at or below theirs, and duration is
moderately above. We therefore use the category and directional probes as the
main mechanism evidence. Removing the four instruction-side queries moves the
macro probe only from 0.610 to 0.603. Retrieval improves slightly and FID
worsens, so the queries act mainly as a FID regularizer.

\begin{figure*}[t]
\centering
\includegraphics[width=\linewidth]{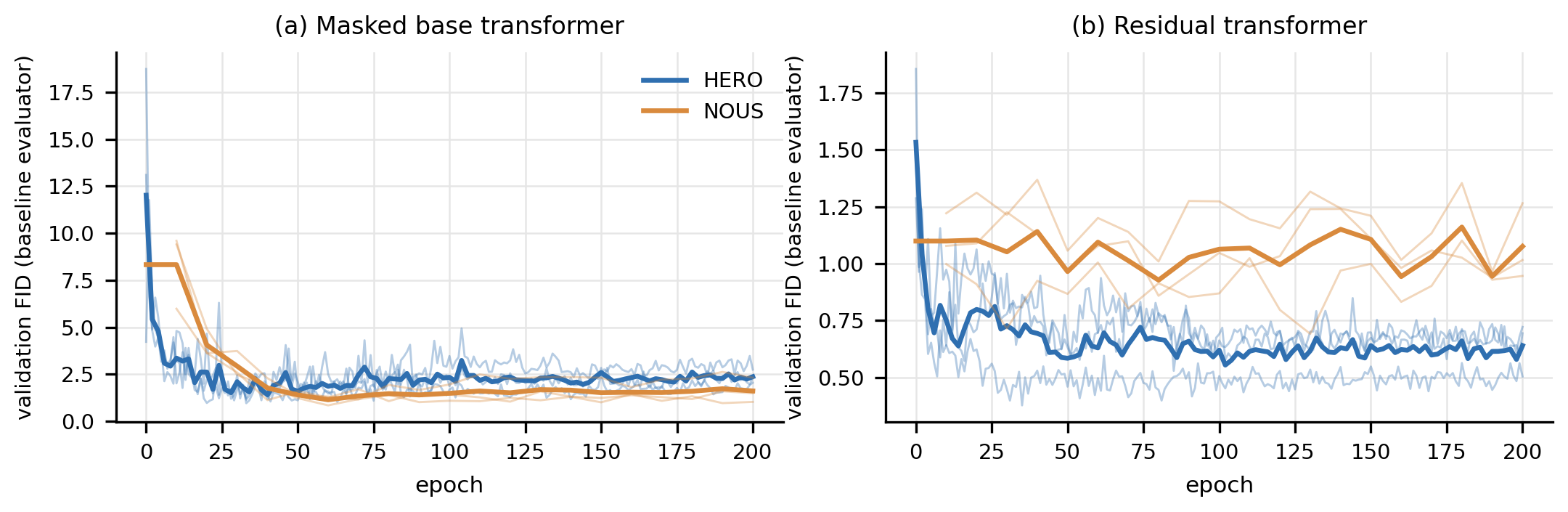}
\caption{Validation convergence of the two strongest baselines during their
200-epoch schedules, averaged over three model seeds (thin lines: individual
seeds). (a)~Masked base transformer; (b)~residual transformer. The curves are
computed with each baseline's own training evaluator on the validation split,
so their scale is not comparable to the main table; they show that both
baselines plateau well before the 200-epoch budget.}
\label{fig:supp-convergence}
\end{figure*}

\noindent \textbf{Baseline convergence.} The main comparison fixes 200 epochs for
every method, which does not by itself establish convergence.
\Cref{fig:supp-convergence} records validation FID for HERO and NOUS (three
seeds; HERO every epoch, NOUS every ten). Both curves flatten before epoch
50--70. Over the last 20 epochs, the masked transformer averages 2.37$\pm$0.48
for HERO and 1.65$\pm$0.55 for NOUS, and the residual transformer averages
0.61$\pm$0.08 and 1.06$\pm$0.10. These curves use each baseline's own evaluator;
they show convergence, not final quality.

\noindent \textbf{Scope and limitations.} Four protocol choices bound the
claims. Motion is reenacted by five performers, not recorded from the
original wearer. The protocol supplies the target duration, and each example
contains a single immediate reaction. FID and R use an in-domain evaluator
adapted on TRAIN. Evaluation is therefore single-step and open-loop, not
closed-loop control. \Cref{sec:supp-rollout} examines the multi-step gap.

\subsection{Architecture and inference details}
\label{sec:supp-exp-protocol}

We use 16 frames per clip, maximum pixels $360\times640$, LoRA
rank 16, and a cache of 16 prompt-end positions and 16 visual slots at layers
9, 18, 27, and 36. RoleAdapter has width 512 and 6.06M parameters; RIV reads layer 36, AEM
combines visual layer 27 with prompt-end states at layer 18, and the adapter uses four
instruction-side queries and eight attention heads. The residual VQ-VAE~\cite{NIPS2017_7a98af17} has
six quantizers with 512 entries and 512-dimensional code vectors, $4\times$
temporal downsampling, and only the first quantizer is initialized from
HumanML3D; the remaining levels are trained on EgoReReal. The
action head has six layers, six heads, latent width 384, FFN width 1,024,
dropout 0.2, and condition width 512.
Inference uses 18 base steps, 5 residual steps, and top-$k$ filtering with a
0.95 cumulative-probability threshold for both stages.
Conditional sampling uses scale 1, i.e.\ no classifier-free guidance; the
guidance-scale control above is a separate training configuration~\cite{ho2022classifierfreediffusionguidance}.
We use the ground-truth duration for all methods; we do not evaluate length
prediction. R-Precision~\cite{Guo_2022_CVPR,Petrovich_2023_ICCV}
and FID~\cite{NIPS2017_8a1d6947} use the evaluator described in
\cref{sec:supp-exp-protocol-brief}: movement Conv1d (259$\to$512$\to$512) + text
BiGRU + motion BiGRU; three evaluator seeds are trained, with FID on the motion
embedding and R on the text--motion head. No method-specific tokenizer is used. All RIVEN numbers use the validation-best checkpoint from the
200-epoch run: the highest VAL R@3 among steps 9{,}000, 10{,}500, and last.
Baselines use their native checkpoint rules: HERO and NOUS take the checkpoint
with the best validation accuracy, and the text-to-motion methods take the
final checkpoint.

We exclude EgoReAct~\cite{zhang2026egoreactegocentricvideodriven3d} from the
quantitative comparison. Its code, models, and data were not publicly available
at the time of writing, and its protocol differs: it consumes streaming
first-person video with metric depth and head dynamics, outputs motion aligned in
the camera frame, and trains on the synthetic HRD benchmark without a text
condition. A faithful comparison would require re-implementing that pipeline and
re-synthesizing its data.


\section{Mechanism analyses}
\label{sec:supp-signature}

\subsection{Scope and protocol}
\label{sec:supp-signature-protocol}

The analyses below ask what the RIV/AEM condition contributes and why the
interface reads hidden states instead of generated text. All numbers use the
source-disjoint split (1{,}854/213/213); models train on TRAIN, and TEST is
generated once after the configurations are frozen. R and FID use the evaluator
described in \cref{sec:supp-exp-protocol-brief}. Attribute metrics (plan,
locomotion, direction, turn, posture, hand, foot slide) are rule-based and
calibrated on TRAIN; they do not depend on that evaluator.

\noindent \textbf{Pairs and metrics.} A \emph{plan signature} is the five-field
tuple used by the structured plan (locomotion, direction, turn, posture,
duration). A \emph{T1 pair} contains two clips from the same source video with
different plan signatures; a \emph{T2 pair} contains two clips with the same
plan signature from different source videos. The \emph{profile} is the
rule-based attribute vector above. In the 2$\times$2 counterfactual grid, the
RIV and the AEM are independently taken from clip A or clip B. Cells are indexed
by (RIV source, AEM source): AA and BB use both channels from the same clip,
while AB and BA are the two off-diagonal swaps. A positive aligned gap means
that the generated profile is closer to the evidence of the clip that supplied
the AEM. Effects are in percentage points (pp); ``ns'' means $p>0.1$.

\noindent \textbf{Terminology.} The pathways are defined by their architecture:
RIV is a global prefix vector, and AEM is token-level cross-attention memory.
RIV is described as carrying a directional intent signal and AEM as carrying
addressable scene evidence; the probes and interventions below test this
description.

\subsection{RIV/AEM counterfactual and stage-wise intervention}
\label{sec:supp-g1}

\noindent \textbf{Pairs.} We form 63 T1 pairs (126 clips) from the same source video but different
reaction plans, and 85 T2 pairs (170 clips) from the same plan signature but
different source videos. Each pair yields a $2\times2$ grid: the intent vector
and the evidence memory are independently taken from clip A or clip B. The
counterfactual block uses three main RIVEN model seeds with
$S=10$ samples per condition; the stage-wise block uses two independent seeds.
Conditions are injected through the same $\mathbf{g},\mathbf{m}$ interface used
at inference; the identity overlay is element-wise equal to the exported
condition. \Cref{tab:supp-g1-counterfactual} reports the counterfactual effects.

\begin{table}[t]
\centering
\footnotesize
\setlength{\tabcolsep}{2.5pt}
\caption{Counterfactual effects in plan/profile space. Positive values mean that
the generated profile moves toward the target of the clip that supplied the
channel; aligned gaps are positive when the profile is closer to the diagonal
clip's evidence. T1 pairs share the source video but differ in plan; T2 pairs
share the plan but come from different sources, so the RIV plan effect is zero
there.}
\label{tab:supp-g1-counterfactual}
\begin{adjustbox}{max width=\linewidth}
\begin{tabular}{@{}lrrr@{}}
\toprule
Test & Effect & Estimate & $p$ \\
\midrule
T1 (same source) & RIV intent (overall) & $-0.50$pp & $0.804$ \\
                 & RIV direction        & $+5.03$pp & $0.077$ \\
                 & RIV locomotion       & $-0.11$pp & ns \\
                 & AEM evidence         & $+7.75$pp & $0.326$ \\
T2 (same plan)   & AEM evidence         & $+11.42$pp & $0.056$ \\
                 & AEM aligned gap (AA) & $+0.324$ & $0.006$ \\
                 & AEM aligned gap (BB) & $+0.492$ & $<0.001$ \\
\bottomrule
\end{tabular}
\end{adjustbox}
\end{table}

\Cref{tab:supp-g1-stage} reports the stage-wise intervention. We null both
channels at one stage while keeping the other stage at the full condition;
$\Delta=\text{full}-\text{null}$.

\begin{table}[t]
\centering
\small
\renewcommand{\arraystretch}{1.08}
\caption{Stage-wise intervention (pp; $\Delta=\text{full}-\text{null}$).
Base is the masked-transformer stage and residual is the residual-transformer
stage; s1/s2 are two independent model seeds. Base removal of both channels is
the dominant effect on retrieval, plan, and coarse attributes; residual removal
affects R@2/R@3 but not plan. Base-both is significant at $p<0.001$ (pooled);
the residual-stage effect is smaller.}
\label{tab:supp-g1-stage}
\begin{adjustbox}{max width=\linewidth}
\begin{tabular}{@{}lrrrr@{}}
\toprule
 & \multicolumn{2}{c}{Base} & \multicolumn{2}{c}{Residual} \\
\cmidrule(lr){2-3}\cmidrule(lr){4-5}
Metric & s1 & s2 & s1 & s2 \\
\midrule
R@1  & $+13.7$ & $+12.2$ & $+1.5$ & $+1.4$ \\
R@2  & $+20.0$ & $+18.5$ & $+2.6$ & $+2.4$ \\
R@3  & $+23.6$ & $+22.4$ & $+3.0$ & $+2.9$ \\
plan & $+10.4$ & $+3.2$  & $+0.5$ & $+0.4$ \\
\bottomrule
\end{tabular}
\end{adjustbox}
\end{table}

\noindent \textbf{Base and residual stages.} Removing both channels at the base
stage lowers R@1 by 12--14pp, R@2 by 18--20pp, R@3 by 22--24pp, plan accuracy by
3--10pp, and direction/locomotion/hand agreement by 11--18pp on both seeds, four
to ten times the residual-stage effect. Residual removal lowers R@2/R@3 by
2--3pp but leaves plan and most coarse attributes unchanged ($\leq2$pp). The
base stage sets coarse action; the residual refines ranking.

\noindent \textbf{RIV and AEM.} In T1, swapping RIV moves direction by $+5.0$pp
($p=0.077$), a marginal effect; locomotion and the overall intent score are not
significant. In T2, with the plan fixed, the diagonal cells show large aligned gaps
($+0.324$ for AA and $+0.492$ for BB, $p\leq0.006$), while the mixed cells are
smaller: AB $+0.210$ ($p=0.067$) and BA $+0.095$ ($p=0.352$). The overall AEM
swap is $+11.4$pp ($p=0.056$). RIV has no plan effect because the plan is fixed.
These observations support AEM as evidence-aligned memory, while RIV carries a
directional tendency.

\subsection{Hidden states versus generated text}
\label{sec:supp-g5}

\noindent \textbf{Setup.} We compare two interfaces on the same videos and the same motion generator
architecture: a 6-quantizer RVQ and base/residual Masked Transformers trained
for 11{,}500 steps (about 200 epochs, batch 32) with three model seeds and
VAL-selected checkpoints. RIVEN reads the prompt-end hidden states through the
RoleAdapter. In the explicit pipeline, the adapted VLM generates
\textless exec\textgreater{} at inference. A frozen CLIP ViT-B/16~\cite{pmlr-v139-radford21a}
encodes the text into $\mathbf{g}$
(pooled EOT) and $\mathbf{m}$ (20 token states), and a text-conditioned head
with the same architecture is trained on the generated training text.
\Cref{tab:supp-g5-main} reports the comparison.

\begin{table}[t]
\centering
\footnotesize
\setlength{\tabcolsep}{3pt}
\caption{Same-budget comparison on the unseen-source test split: 200 epochs,
three model seeds, VAL-selected checkpoints, $S=15$, three evaluator seeds.
RIVEN reads prompt-end hidden states; the explicit arm conditions on text
generated by the same VLM. The RIVEN row is the main-table R@3 model.}
\label{tab:supp-g5-main}
\begin{adjustbox}{max width=\linewidth}
\begin{tabular}{@{}lrrrr@{}}
\toprule
Method & FID$\downarrow$ & R@1$\uparrow$ & R@2$\uparrow$ & R@3$\uparrow$ \\
\midrule
RIVEN & 2.52\,$\pm$\,0.61 & 0.198\,$\pm$\,0.008 & 0.325\,$\pm$\,0.007 & 0.419\,$\pm$\,0.006 \\
Explicit & 3.01\,$\pm$\,0.82 & 0.170\,$\pm$\,0.005 & 0.294\,$\pm$\,0.009 & 0.390\,$\pm$\,0.012 \\
\bottomrule
\end{tabular}
\end{adjustbox}
\end{table}

\noindent \textbf{Hidden state versus generated text.} At the same budget,
replacing the hidden state with the VLM's generated reaction text raises FID from
2.52 to 3.01 and lowers R@1/R@2/R@3 from 0.198/0.325/0.419 to 0.170/0.294/0.390. All
three seeds agree in direction: per-seed FID differences (text minus hidden) are
$+0.52$, $+0.78$, $+0.15$, and R@1 differences are $-3.3$, $-2.9$, $-2.4$ points.
Hidden-state conditioning therefore outperforms the implemented explicit-text pipeline.
Because the explicit arm also uses a frozen CLIP text encoder, this comparison
does not separate information lost during generation from the encoder interface;
it establishes the advantage of hidden-state conditioning over this pipeline.

\noindent \textbf{Latency.} On 32 validation clips on one A100-SXM4 80\,GB GPU
with matched batching, VLM prefill is $197$ms, decoding
160 tokens is $1{,}368$ms, the RoleAdapter is $2.5$ms, CLIP text encoding is
$6$ms, and motion generation at $S=15$ is $180$ms per clip. Online RIVEN is
$379$ms/clip; the explicit pipeline is $1{,}751$ms/clip, a $4.6\times$ cost
dominated by decoding.

\subsection{Summary}
\label{sec:supp-signature-summary}

The two analyses support this division of labor: the base stage sets coarse
action, the residual stage refines retrieval, RIV carries direction, and AEM
generalizes across scenes. At equal budget, reading prompt-end hidden
states outperforms committing the decision to generated text, and it avoids
decoding cost.

\FloatBarrier


\section{Exploratory study: chaining single-step reactions}
\label{sec:supp-rollout}

Single-step benchmarks do not show what happens when a model is chained across
several reactions. The analysis below is exploratory and is not used for model
selection.

\noindent \textbf{Setup.} RIVEN predicts one reaction from a clip ending at
reaction onset and has no motion-feedback path, so a chain can be formed only by
changing the condition at each step. We build chains from same-source VAL and
TEST events ordered by timestamp, keeping adjacent reactions at most 60\,s apart;
at $K=3$ this gives 43 chains, 29 sources, and 129 events. Each step draws 10
samples from the three main-table checkpoints with GT duration. We compare
\emph{fresh} (each event's own condition), \emph{stale} (step-0 condition
reused), \emph{lagged} (previous step's condition), and \emph{wrong-source}
(another source's condition at the same position). Intent is measured with the
analysis encoder of \cref{sec:supp-g1}: each generated segment is ranked against
the $K$ GT segments, giving own-intent accuracy and a drift rate. Path drift is
the root-position distance to the GT chain; CIs use a source-clustered bootstrap.

\begin{table}[t]
\centering
\small
\setlength{\tabcolsep}{3pt}
\caption{Chaining single-step reactions at $K=3$ (43 chains, 29 held-out
sources, 3 model seeds, 10 samples per step). Drift rate: fraction of later
steps ($k=2,3$) whose closest GT intent is not their own. Root drift: median root
position error against the GT chain after three reactions. The wrong-source
control is discussed in the text but omitted here because its rank is not
interpretable; its path drift is $+0.51$\,m larger than fresh ($p=0.002$).
Exploratory only.}
\label{tab:supp-rollout}
\begin{tabular*}{\columnwidth}{@{\extracolsep{\fill}}lrrrrr@{}}
\toprule
 & & \multicolumn{3}{c}{own intent ($k$=1/2/3)} & root drift \\
\cmidrule(lr){3-5}
Regime & drift$\downarrow$ & 1st & 2nd & 3rd & med.\ (m)$\downarrow$ \\
\midrule
fresh      & 0.569 & 0.61 & 0.42 & 0.44 & 0.73 \\
lagged     & 0.698 & 0.60 & 0.29 & 0.32 & 0.81 \\
stale      & 0.753 & 0.62 & 0.30 & 0.20 & 0.88 \\
\bottomrule
\end{tabular*}
\end{table}

\noindent \textbf{Findings.} Fresh tracks the scene but decays (own-intent
accuracy 0.61/0.42/0.44; drift 0.569); stale freezes at the step-0 intent
(0.62/0.30/0.20; drift 0.753); lagged trails by one step (drift 0.698). Even
fresh is wrong on more than half of later steps, so re-observation alone does
not preserve intent.

Wrong-source conditioning shows why rank alone is insufficient: its 3-way rank is
close to fresh (0.32/0.33/0.51), but its similarity to the correct GT is lower
(cosine $-0.186$, $p<0.001$) and its path drift is $+0.51$\,m larger
($p=0.002$).

Per-step quality is stable, but path error accumulates: median root drift grows
0.32/0.56/0.73\,m for fresh and 0.33/0.58/0.88\,m for stale over three steps,
and reaches 0.80/0.88\,m at $K=4$. Signed error is near zero and
adjacent-segment errors are uncorrelated ($r=0.08$), so the drift is
independent-error accumulation, not degrading single-step quality.

\noindent \textbf{Post-hoc fixes do not close the loop.} Selecting among the 10
samples with the executed state gives no gain over sample 0 (1.12\,m at step 3);
a GT-selected oracle improves by only 14\%. A 6-frame crossfade halves the seam
pose gap (0.182 to 0.106) but leaves the path unchanged and raises MPJPE (0.366
to 0.420).

\noindent \textbf{Implications.} A multi-step system needs the executed body
state (root position, heading, pose) in the condition together with a new
observation; conditioning alone is not state. Multi-step models should report
intent retention and path drift alongside per-step quality. Post-hoc selection
and smoothing are interface polish, not closed-loop feedback. RIVEN remains a
working single-step system and a concrete starting point, but it has neither a
state input nor closed-loop perception.

\noindent \textbf{Limitations.} Chains use timestamp proximity and are not
verified frame by frame; the GT chain is a constructed reference. Intent uses
the analysis encoder, the 3-way rank is insensitive to whether the condition is
used, and durations are GT. The $K=4$ intent numbers cover 27 chains.

\end{document}